\documentclass[10pt,twocolumn,letterpaper]{article}

\usepackage[pagenumbers]{cvpr}

\usepackage{algorithm}
\usepackage{algpseudocode}
\usepackage{longtable}

\usepackage{stfloats}

\definecolor{cvprblue}{rgb}{0.21,0.49,0.74}
\usepackage[pagebackref,breaklinks,colorlinks,allcolors=cvprblue]{hyperref}

\def\confName{CVPR}
\def\confYear{2027}

\title{Reward-Tilted Noise for Generative Robot Policies}

\makeatletter
\newcommand{\authornote}[2]{\protected@xdef\@thanks{\@thanks\protect\footnotetext[#1]{#2}}}
\makeatother
\author{%
Orin Pechler$^{1,\dagger}$ \quad
Pedro M. P. Curvo$^{1,2,\dagger}$ \\
Abhi Gupta$^{4,5}$ \quad
Cees G. M. Snoek$^{1,2}$ \quad
Jan-Willem van de Meent$^{1,3}$ \\
Floor Eijkelboom$^{1,3}$ \\
{
$^{1}$University of Amsterdam \quad
$^{2}$VISLab \quad
$^{3}$AMLab \quad
$^{4}$MIT, ORC \quad
$^{5}$MIT, CSAIL
}%
\authornote{2}{Equal contribution.}%
\authornote{0}{Corresponding author: \texttt{orin.pechler@student.uva.nl}}%
}

\begin{document}
\maketitle
\begin{figure*}[!b]
    \centering
    \includegraphics[width=0.90\textwidth]{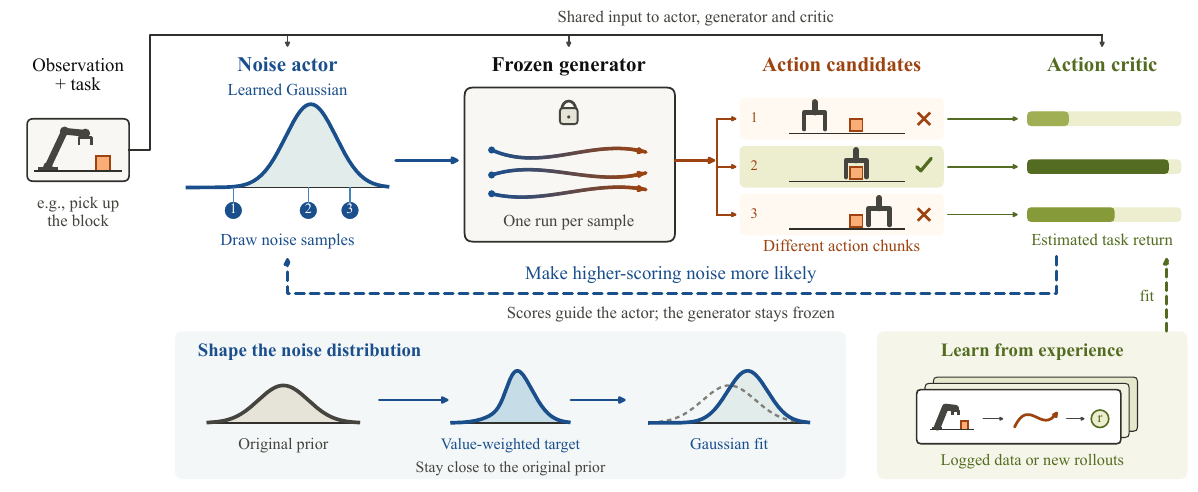}
    \caption{\textbf{Reward-Tilted Noise (RTN).} An action-space critic learns from transitions without noise labels. Its scores train an observation-conditioned Gaussian noise actor to favor higher-value actions while regularizing toward the noise prior. Actor updates use multiple generated candidates without differentiating through the frozen generator or critic. At deployment, the actor's noise produces an action chunk with one generator call and no critic evaluation.}
    \label{fig:method_overview}
\end{figure*}

\begin{abstract}
A pretrained robot policy may produce successful behaviors yet sample them too rarely. We introduce Reward-Tilted Noise (RTN), which learns an observation-conditioned distribution over a frozen policy's input noise. An action-space critic learns from logged or newly collected transitions without requiring the noise inputs that generated them. Critic values define a noise target that induces a reward-tilted action distribution. We approximate this target with a Gaussian noise actor, trained using score-function updates and KL regularization toward the prior. Training requires no differentiation through the generator or critic, and deployment uses one actor pass and one generator call without critic evaluation or candidate selection. Task-specific RTN actors improve the frozen $\pi_{0.5}$ policy's average success across MetaWorld's 50 tasks from 55.3\% to 67.6\%, compared with 65.7\% for DSRL-SAC. On LIBERO-10, a shared RTN noise actor achieves 46.8\% success, compared with 45.2\% for DSRL-SAC and 42.6\% for $\pi_{0.5}$.
\end{abstract}

\section{Introduction}
\label{sec:intro}

Diffusion and flow models have emerged as powerful approaches to robot policy learning, from task-specific methods such as Diffusion Policy~\cite{chi2023diffusionpolicy} to large pretrained policies such as Octo~\cite{ghosh2024octo}, RDT-1B~\cite{liu2024rdt}, and $\pi_{0.5}$~\cite{physicalintelligence2025pi05}. These models represent rich, multimodal distributions over action sequences by progressively transforming samples from a simple noise distribution into actions conditioned on the robot's observations. While pretrained policies can provide a strong starting point for downstream tasks, their behavior may still need to be adapted to achieve reliable task performance. In this work, we focus on policies with deterministic sampling procedures, such as flow-based policies.

Adapting these policies typically involves fine-tuning their parameters on task-specific data. Reinforcement learning methods such as Diffusion-QL~\cite{wang2023diffusionql} and Diffusion Policy Policy Optimization (DPPO)~\cite{ren2025dppo} improve generative policies by updating the models themselves. However, updating large generative models can require substantial computation and GPU memory, particularly when optimization involves backpropagation through multiple sampling steps. Repeating this process across many downstream tasks further increases training and model-storage costs. Task-specific weight updates can also degrade previously learned skills, as observed when fine-tuning pretrained robot policies on individual tasks~\cite{murray2026flowdagger}. These computational and retention concerns motivate adapting behavior while keeping the pretrained generator fixed.

A promising alternative is to adapt the generator's input-noise distribution: if successful behavior is already available, sampling the corresponding noise more often can improve performance. We introduce \emph{Reward-Tilted Noise} (RTN), a simple actor--critic method that learns which noise to sample directly from the values of the generated actions. RTN separates value learning in action space from policy improvement in noise space, so its critic can learn from ordinary transitions without requiring the noise that generated them.
Building on control as inference~\cite{levine2018reinforcement} and recent work on noise-space reward alignment~\cite{venkatraman2025outsourced,shin2026npo,eyring2025noise}, we use these action values to define a target distribution over noise. For a deterministic generator, reweighting noise samples according to the value of their generated actions induces exactly the corresponding reward-tilted action distribution. This correspondence allows us to formulate policy improvement directly in noise space, while estimating action values in the original action space.

Concretely, RTN fits a lightweight, observation-conditioned Gaussian noise actor to this target using score-function gradients and an analytic KL penalty toward the original noise prior. Actor updates use scalar critic scores, requiring no differentiation through either the generator or the critic. We reuse generated noise--action pairs across actor updates through importance sampling, avoiding repeated generation for cached samples. At deployment, RTN requires a single noise sample and one execution of the unchanged generative sampler, without online optimization, critic evaluation, or candidate selection.

RTN shares the noise-adaptation interface of Diffusion Steering via Reinforcement Learning (DSRL)~\cite{wagenmaker2025steering}, but differs in how action values reach the noise actor. DSRL-SAC learns its critic in noise space, so its transitions must record the generating noise; demonstrations and logged data without these noise labels cannot be used directly. Its noise-aliasing variant accepts ordinary transitions by first learning an action-space critic, then distilling its predictions into a separate noise-space critic whose gradients guide the actor. RTN uses the action values directly, avoiding the intermediate critic while retaining the ability to learn from transitions without noise labels.

We evaluate RTN on MetaWorld~\cite{yu2020meta} and LIBERO-10~\cite{liu2023libero}, considering both task-specific and shared noise actors. We compare against $\pi_{0.5}$ and DSRL-SAC, and investigate the effects of noise sampling at deployment, KL regularization, and demonstrations without noise labels.
\section{Background}
\label{sec:background}
\subsection{Frozen Generative Robot Policies}
\label{sec:flow_vlas}

A generative robot policy produces actions conditioned on the robot's observations and a task instruction, which we denote together by $s$. We consider policies that generate an action chunk $a$: a short sequence of control commands, such as end-effector displacements and gripper commands. The policy transforms Gaussian noise into an action chunk conditioned on $s$, so different noise samples can produce different behavior for the same observation and task.

Flow-based policies perform this transformation by integrating a learned velocity field~\cite{physicalintelligence2025pi05},
\begin{equation}
    \frac{\mathrm d x_t}{\mathrm d t}=v_t^\theta(x_t\mid s),
    \label{eq:background_flow_sampler}
\end{equation}
where $x_t$ is the intermediate action chunk, $t$ indexes the flow, and $\theta$ denotes the pretrained parameters. Starting from Gaussian noise, the numerical sampler follows this field to produce the action chunk. We write the complete sampling procedure as $a=G(s,z)$, where $z$ is the input noise. With the parameters and sampling procedure fixed, $G$ is deterministic: the same observation and noise produce the same action chunk. This lets us change the policy's behavior by changing its noise inputs while keeping the generator frozen.

\subsection{Off-Policy Action-Value Learning}
\label{sec:rl_background}

We seek to maximize the expected discounted sum of task rewards. The action-value function $Q^\pi(s,a)$ is the expected discounted return from executing chunk $a$ at observation $s$, then following policy $\pi$. We record interactions as transitions $(s,a,r,s',\gamma_c)$, where $r$ is the accumulated discounted reward during the chunk and $s'$ is the next observation. For a chunk of $H$ control steps, $\gamma_c=\gamma^H$, where $\gamma$ is the per-step discount. We set $\gamma_c=0$ at episode termination.

An action critic $Q_\psi(s,a)$ learns to estimate action values from these transitions. Off-policy learning allows it to combine new interactions with previously collected experience, including demonstrations. These data need not record the noise inputs that generated the actions.

We use the value-learning updates of Implicit Q-Learning (IQL)~\cite{kostrikov2022offline}. Given recorded transitions $\mathcal D$, IQL fits a state-value function $V_\nu$ to an upper expectile of the action values:
\begin{equation}
    \mathcal{L}_V(\nu) =
    \mathbb{E}_{(s,a)\sim\mathcal{D}}
    \left[
        L_2^\beta\left(
            Q_{\bar{\psi}}(s,a) - V_\nu(s)
        \right)
    \right],
\end{equation}
where $L_2^\beta(u)=\left|\beta-\mathbf{1}(u<0)\right|u^2$, $\beta\in(0.5,1)$, and $Q_{\bar\psi}$ is a slowly updated target critic. This asymmetric loss penalizes underestimating an action value more strongly than overestimating it, giving greater weight to higher-value actions in the data. The critic then learns from the chunk reward and the estimated value of the next observation:
\begin{equation}
    \begin{aligned}
        y&=r+\gamma_c V_\nu(s'),\\
        \mathcal L_Q(\psi)&=\mathbb E_{\mathcal D}\left[(Q_\psi(s,a)-y)^2\right],
    \end{aligned}
    \label{eq:critic_target}
\end{equation}
with $y$ held fixed during the critic update. These targets use recorded transitions and the value function, so they require no generator calls or samples from the noise actor. RTN uses the learned action values to guide its own actor updates.

\subsection{Control as Inference}
\label{sec:rl_inference}
\begin{figure}[t]
    \centering
    \includegraphics[width=\columnwidth]{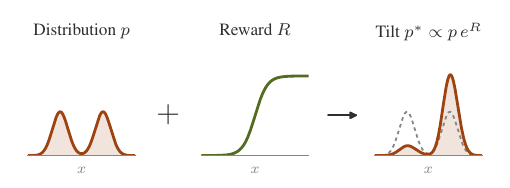}
    \caption{\textbf{The Gibbs principle.} Exponential tilting shifts probability toward higher reward. The dashed curve shows the reference distribution $p$; here, $R=Q/\tau$.}
    \vspace{-1em}
    \label{fig:gibbs_principle}
\end{figure}

Control as inference views policy improvement as inference over actions~\cite{levine2018reinforcement}. A reference policy $\pi_{\mathrm{ref}}(a\mid s)$ serves as a prior, describing which actions are likely before accounting for the task objective. For a fixed action-value function $Q$ and temperature $\tau>0$, exponential reweighting gives the \emph{reward-tilted} target
\begin{equation}
    \pi^\star(a\mid s)=
    \frac{\pi_{\mathrm{ref}}(a\mid s)}{Z(s)}
    \exp\!\left(\frac{Q(s,a)}{\tau}\right),
    \label{eq:background_tilt}
\end{equation}
where $Z(s)=\mathbb E_{a\sim\pi_{\mathrm{ref}}(\cdot\mid s)}[\exp(Q(s,a)/\tau)]$ is the normalizing constant, assumed positive and finite. This target plays the role of a posterior over actions, combining the reference policy's preferences with estimated returns.

Reweighting increases the relative probability of higher-value actions. For two actions with equal reference density, the action with the higher value receives greater density under the target. Actions outside the reference policy's support remain unavailable. Smaller temperatures favor high-value actions more strongly; larger temperatures keep the target closer to the reference policy (Fig.~\ref{fig:gibbs_principle}). The Gibbs variational principle makes this tradeoff explicit: $\pi^\star$ maximizes
\begin{equation}
    \begin{aligned}
        \mathcal F_s(\pi)
        =\mathbb E_{a\sim\pi(\cdot\mid s)}[Q(s,a)] -\tau D_{\mathrm{KL}}\!\left(
            \pi(\cdot\mid s)\Vert\pi_{\mathrm{ref}}(\cdot\mid s)
        \right).
    \end{aligned}
    \label{eq:background_regularized_objective}
\end{equation}
The first term rewards higher action values, while the KL penalty discourages departure from the reference policy. The temperature $\tau$ sets the strength of this penalty.

Substituting the reward-tilted target into the KL divergence gives
\begin{equation}
    \mathcal F_s(\pi)=\tau\log Z(s)
    -\tau D_{\mathrm{KL}}\!\left(\pi(\cdot\mid s)\Vert\pi^\star(\cdot\mid s)\right).
    \label{eq:background_variational_identity}
\end{equation}
For fixed $Q$, $Z(s)$ does not depend on $\pi$, so the objective is maximized at $\pi=\pi^\star$. Within a restricted policy family, maximizing it is equivalent to minimizing KL to the tilted target. We use this equivalence to fit a noise distribution whose generated actions approximate that target.

\section{Reward-Tilted Noise}
\label{sec:method}

Reward-Tilted Noise (RTN) adapts a frozen generative policy by learning which noise inputs to sample. An action critic scores generated actions, and an observation-conditioned noise actor learns to favor inputs with higher scores. We derive the target noise distribution and fit the actor using only forward evaluations of the generator and critic.

\subsection{Problem Setup}
\label{sec:problem_setup}

Let $p_0=\mathcal N(0,I)$ be the prior over the noise $z\in\mathbb R^{T\times d_z}$, one $d_z$-dimensional vector per chunk step. Passing this noise through the frozen generator defines the reference policy $\pi_{\mathrm{ref}}$:
\begin{equation}
    z\sim p_0,\qquad a=G(s,z).
    \label{eq:adapted_policy}
\end{equation}
We adapt this policy by replacing the prior with an observation-conditioned noise actor $q_\phi(z\mid s)$. Its samples pass through the same generator, inducing the adapted policy $\pi_\phi$:
\begin{equation}
    z\sim q_\phi(\cdot\mid s),\qquad a=G(s,z).
    \label{eq:noise_actor_policy}
\end{equation}
The generator's parameters and its mapping from noise to actions remain fixed.

An action critic $Q_\psi(s,a)$ learns from replayed transitions and optional demonstrations using the IQL updates in Sec.~\ref{sec:rl_background}. Its data need not record the generating noise. The critic scores actions produced by $G$, supplying the signal for learning the noise actor. Figure~\ref{fig:method_overview} summarizes this workflow.

\begin{figure*}[!t]
    \centering
    \includegraphics[width=\textwidth]{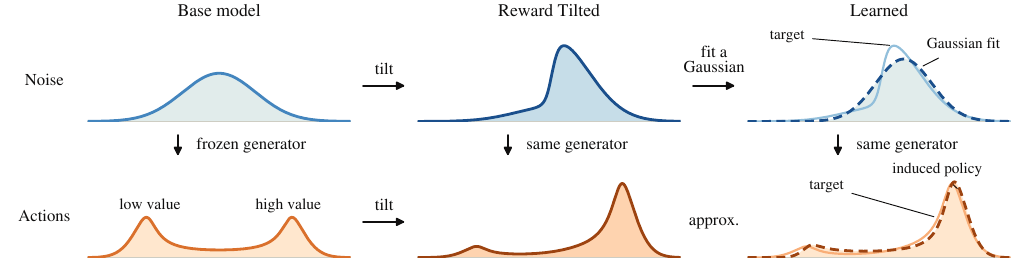}
    \caption{\textbf{Reweighting the noise reweights the actions, while the generator stays frozen.}
    \textbf{Left:} the Gaussian noise prior (blue) produces a bimodal action distribution (orange) through the frozen generator.
    \textbf{Middle:} darker curves show the reward-tilted targets; tilting noise according to the value of its generated action gives the same action distribution as tilting the actions directly.
    \textbf{Right:} a Gaussian fitted by minimizing reverse KL to the noise target induces an approximate action policy, with solid target curves overlaid for comparison with the dashed approximations.}
    \label{fig:reward_tilt_commutes}
\end{figure*}

\subsection{Tilting the Action Distribution Through Noise}
\label{sec:motivation}

Holding $Q_\psi$ fixed, we seek the reward-tilted action distribution in Eq.~\eqref{eq:background_tilt} with $Q=Q_\psi$.
This target favors actions with higher critic values while retaining the reference policy's preferences. We seek to realize it by changing the generator's noise inputs.

Each noise input $z$ produces an action $G(s,z)$, so we can score the noise by the value of that action. Applying the same exponential reweighting to the noise prior gives
\begin{equation}
    q^\star(z\mid s)
    =\frac{p_0(z)}{Z(s)}
    \exp\!\left(\frac{Q_\psi(s,G(s,z))}{\tau}\right).
    \label{eq:tilted_noise_target}
\end{equation}
This target favors noise inputs that produce higher-value actions while retaining the prior's influence.

Sampling $z\sim q^\star(\cdot\mid s)$ and passing it through $G$ produces exactly the action distribution $\pi^\star$~\cite{venkatraman2025outsourced,shin2026npo,eyring2025noise}. To see why, consider all noise inputs that generate a given action: each receives the same exponential weight, so their combined contribution to that action is reweighted by the same factor. Averaging these weights over the noise prior is also equivalent to averaging them over the reference action distribution, which gives the same normalizer $Z(s)$. This correspondence holds even when several noise inputs produce the same action; it does not require an invertible generator (Fig.~\ref{fig:reward_tilt_commutes}; Supp.~\ref{sec:tilting_proof}).

By the same Gibbs variational principle used in Sec.~\ref{sec:rl_inference}, the tilted noise distribution solves
\begin{equation}
    \begin{aligned}
        q^\star=\arg\max_q\Bigl\{
        &\mathbb E_{z\sim q(\cdot\mid s)}[Q_\psi(s,G(s,z))]\\
        &-\tau D_{\mathrm{KL}}\!\left(q(\cdot\mid s)\Vert p_0\right)\Bigr\}.
    \end{aligned}
    \label{eq:noise_policy_improvement}
\end{equation}
We can therefore pursue the desired action distribution by optimizing an objective in noise space. The critic rewards noise inputs through the actions they generate, while the KL penalty keeps the noise distribution close to its prior.

Regularizing the noise also limits how far the action policy moves from the reference. Passing distributions through the same generator cannot increase their KL divergence~\cite{eyring2025noise}:
\begin{equation}
    D_{\mathrm{KL}}\!\left(
        \pi_\phi(\cdot\mid s)\Vert\pi_{\mathrm{ref}}(\cdot\mid s)
    \right)
    \leq
    D_{\mathrm{KL}}\!\left(q_\phi(\cdot\mid s)\Vert p_0\right).
    \label{eq:method_action_kl_bound}
\end{equation}
The noise penalty can be stricter when different inputs produce the same action. The bound holds for samples from the trained actor; deploying its mean or a narrowed distribution is a separate choice that it does not cover.

\subsection{Fitting the Noise Actor and Action Critic}
\label{sec:policy_improvement}

We approximate the tilted noise target with an observation-conditioned Gaussian,
\begin{equation}
    q_\phi(z\mid s)=\mathcal N\!\left(\mu_\phi(s),\operatorname{diag}(\sigma_\phi^2(s))\right),
    \label{eq:noise_actor_gaussian}
\end{equation}
whose mean and positive standard deviations are predicted from $s$. We fit the actor by minimizing the reverse KL divergence $D_{\mathrm{KL}}(q_\phi\Vert q^\star)$~\cite{neumann2011variational,ranganath2014black}. For a fixed critic, substituting the tilted target gives the equivalent maximization objective
\begin{equation}
    \begin{aligned}
        \mathcal J_s(\phi)
        &=\mathbb E_{z\sim q_\phi(\cdot\mid s)}
          \bigl[Q_\psi(s,G(s,z))\bigr]-\tau\mathcal R_\phi(s)\\
        &=\tau\left[\log Z(s)-D_{\mathrm{KL}}\!\left(q_\phi\Vert q^\star\right)\right],
    \end{aligned}
    \label{eq:actor_objective}
\end{equation}
where $\mathcal R_\phi(s)=D_{\mathrm{KL}}(q_\phi(\cdot\mid s)\Vert p_0)$. The first line balances higher action values against departure from the noise prior. The second shows that this balance fits the tilted target: because $Z(s)$ does not depend on $\phi$, maximizing $\mathcal J_s$ minimizes the KL to $q^\star$ without computing the normalizer (Supp.~\ref{sec:variational_details}). The second line also identifies $\mathcal J_s/\tau$ as an evidence lower bound (ELBO) on $\log Z(s)$, with the gap given by the KL divergence to the target~\cite{neumann2011variational,vandemeent2016blackbox}.

For the diagonal Gaussian actor and standard normal prior, the penalty has the closed form
\begin{equation}
    \mathcal R_\phi(s)
    =\frac12\sum_{j}
      \left(\mu_{\phi,j}^2+\sigma_{\phi,j}^2-1-\log\sigma_{\phi,j}^2\right),
    \label{eq:method_gaussian_kl}
\end{equation}
with $j$ indexing the coordinates of $z$, and means and standard deviations evaluated at $s$. We can compute both the penalty and its gradient directly from the actor's outputs, without evaluating the generator or critic. This leaves the expected action-value term to estimate from samples.

We estimate its gradient using a score-function estimator, also known as REINFORCE~\cite{williams1992simple}. For each observation, draw $K\geq2$ independent noise samples from the current actor, generate their actions, and compare each score with the average of the others~\cite{kool2020estimating}:
\begin{equation}
    \begin{aligned}
        z_i&\sim q_\phi(\cdot\mid s),
        &v_i&=Q_\psi(s,G(s,z_i)),\\
        b_i&=\frac{1}{K-1}\sum_{j\neq i}v_j,
        &i&=1,\ldots,K.
    \end{aligned}
    \label{eq:method_loo_baseline}
\end{equation}
The leave-one-out baseline $b_i$ gives a relative score $v_i-b_i$, indicating how a candidate compares with the others. Combining these scores with the analytic KL gradient gives
\begin{equation}
    \begin{aligned}
        \widehat{\nabla_\phi\mathcal J_s}
        &=\frac1K\sum_{i=1}^K
          (v_i-b_i)\nabla_\phi\log q_\phi(z_i\mid s)\\
        &\quad-\tau\nabla_\phi\mathcal R_\phi(s).
    \end{aligned}
    \label{eq:actor_gradient}
\end{equation}
The value term encourages the actor to assign more probability to noise with higher relative scores. We hold the sampled noise, scores, and baselines fixed during differentiation: gradients pass only through the actor's log density and KL penalty. The generator and critic therefore need only forward evaluations.

Leaving each sample out of its own baseline makes the baseline independent of that sample, so subtracting it preserves the expected gradient. For a fixed critic and independent fresh samples, the estimator is unbiased under standard regularity conditions (Supp.~\ref{sec:estimator_details}). We average it across observations for each update. The resulting policy still depends on critic accuracy and the Gaussian actor's ability to represent the target (Supp.~\ref{sec:two_approximation_details}). Each fresh group requires $K$ generator and critic evaluations; Sec.~\ref{sec:replay_noise} explains how we reuse generated candidates across updates.

The critic learns from transitions collected by the adapted policy and, when available, offline demonstrations. We use the IQL updates in Sec.~\ref{sec:rl_background}, with target $r+\gamma_c V_\nu(s')$ from Eq.~\eqref{eq:critic_target}. This lets both data sources contribute without recorded noise inputs or generator calls during critic updates. As new interactions enter replay, the critic learns from the adapted policy's experience and supplies updated scores for actor training.

\subsection{Noise Replay, Training, and Deployment}
\label{sec:replay_noise}
\label{sec:policy_evaluation}
\label{sec:training_deployment}

During online collection, the actor draws $K$ noise samples and the generator produces their action chunks. We execute the first chunk, store its transition for critic learning, and cache all candidates for actor updates. Only the executed chunk has an observed outcome; the others rely on critic estimates.

For a fixed observation, the frozen generator always maps a given noise input to the same action, so cached actions remain valid across actor updates. We store each noise sample's log probability under the collecting actor. As the actor changes, we correct for the earlier sampling distribution $q_{\mathrm{old}}$ using the importance ratio
\begin{equation}
    w_\phi(z,s)=\frac{q_\phi(z\mid s)}{q_{\mathrm{old}}(z\mid s)}.
    \label{eq:noise_importance_weight}
\end{equation}
We rescore cached actions with the current critic and recompute their leave-one-out baselines. Weighting each score-function contribution by this ratio gives
\begin{equation}
    \begin{aligned}
        \widehat{\nabla_\phi\mathcal J_s}
        &=\frac1K\sum_{i=1}^K w_\phi(z_i,s)
          (v_i-b_i)\nabla_\phi\log q_\phi(z_i\mid s)\\
        &\quad-\tau\nabla_\phi\mathcal R_\phi(s).
    \end{aligned}
    \label{eq:method_actor_gradient_is}
\end{equation}
The weights account for the change in noise probabilities; the analytic KL term is unchanged. Rescoring requires critic evaluations but no new generator calls. As with fresh samples, gradients pass only through the actor's log density and KL penalty (Supp.~\ref{sec:estimator_details}).

In practice, we use a PPO-style clipped surrogate~\cite{schulman2017proximal} to discourage large changes from the collecting actor. Clipping limits the incentive to move probability ratios farther in the direction favored by each relative score, so the implemented update approximates the unclipped importance-weighted gradient. Training alternates critic updates from transitions with actor updates from cached candidates; Algorithm~\ref{alg:rtn} in Supp.~\ref{sec:algorithm_details} gives the full procedure.

At deployment, the actor supplies one noise input, either a sample or its predicted mean, to the frozen generator. Producing an action chunk requires one actor pass and one generator call, with no critic evaluation, candidate selection, or online optimization.

\section{Experiments}
\label{sec:experiments}

We evaluate RTN using a separate noise actor for each task (\emph{specialist}) or one shared across tasks (\emph{generalist}), while keeping $\pi_{0.5}$ frozen. We compare both settings with $\pi_{0.5}$ and DSRL-SAC, then examine the effects of deployment noise, KL regularization, and offline expert data. Supp.~\ref{sec:implementation_details} gives further implementation details.

\begin{figure*}[t]
    \centering
    \includegraphics[width=\textwidth]{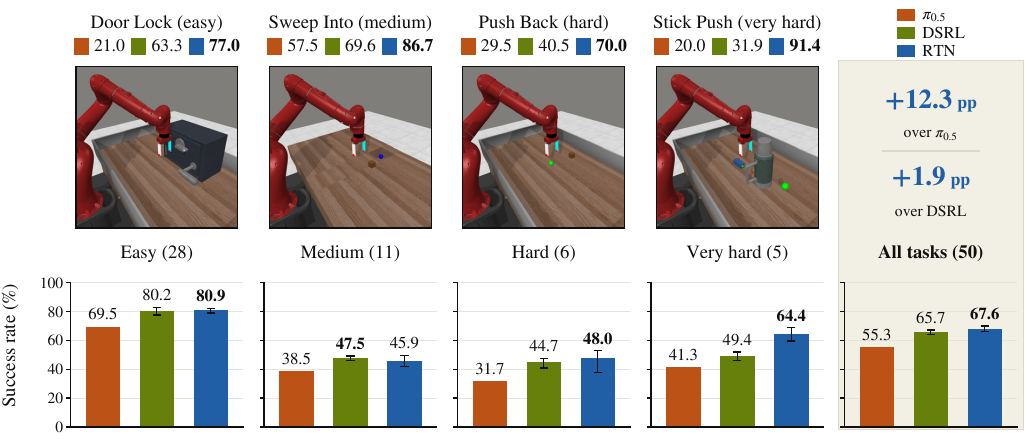}
    \caption{\textbf{Specialist noise actors on MetaWorld.} Success rates (\%) with sampled noise, evaluated on 200 episodes per task. Top: one example task per difficulty group, selected after inspecting the results, with its scene below; the best value in each row is bold. Bottom: averages across every task in each group and across all 50 tasks; the shaded panel gives RTN's gain on the 50-task average in percentage points (pp). RTN uses expert transitions in critic training; DSRL uses online transitions only. Values for DSRL and RTN are means over five training seeds; error bars show the range (minimum to maximum) across seeds.}
    \vspace{-1em}
    \label{fig:specialist_results}
\end{figure*}

\begin{figure}[t]
    \centering
    \includegraphics[width=\linewidth]{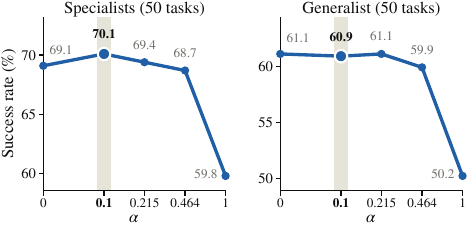}
    \vspace{-1em}
    \caption{\textbf{Deployment noise scale.} RTN's average success rate (\%) over the 50 MetaWorld tasks when sampling $z\sim\mathcal N\bigl(\mu_\phi(s),\operatorname{diag}(\alpha^2\,\sigma^2_\phi(s))\bigr)$, for the specialists and for the generalist. $\alpha=0$ uses the mean noise and $\alpha=1$ the learned standard deviation. Results are from one training run, with 200 evaluation episodes per task drawn with a held-out evaluation seed.}
    \label{fig:alpha_ablation}
\end{figure}

\subsection{Experimental Setup}
\label{experimentalsetup}

\noindent\textbf{Benchmarks and frozen policies.}
We evaluate specialists and a generalist on MetaWorld's 50 manipulation tasks~\cite{yu2020meta}, and a generalist on LIBERO-10's ten long-horizon tasks~\cite{liu2023libero}. We use frozen $\pi_{0.5}$ checkpoints released by RLinf~\cite{chen2025pirl}: one fine-tuned on 2,500 demonstrations covering all MetaWorld tasks, and one on 40 demonstrations across the four LIBERO suites. Following Seo et al.~\cite{seo2023masked}, we group MetaWorld results by task difficulty: easy, medium, hard, and very hard.

\noindent\textbf{Baselines.}
We compare RTN with $\pi_{0.5}$ and DSRL-SAC~\cite{wagenmaker2025steering}, which trains a noise actor using a noise-space critic. We use DSRL-SAC's original hyperparameters, add the task instruction to its observations, and disable image augmentation. We refer to DSRL-SAC as DSRL below. Both RTN and DSRL predict a $d_z$-dimensional noise vector repeated across the action chunk and use networks of matched size; RTN additionally trains a value network. 

\noindent\textbf{Training budgets and data.}
Both methods use 50k environment steps per specialist and 500k steps for the MetaWorld and LIBERO-10 generalists. Generalist budgets are shared across tasks. For the MetaWorld specialists we report the main results across five training seeds, whereas we use three training seeds for the MetaWorld generalists and one training run for the LIBERO-10 generalist. On MetaWorld, RTN mixes online and expert transitions equally for critic training~\cite{ball2023efficient}, using 48 demonstrations per task from the generator's fine-tuning dataset. DSRL uses only online data. We also evaluate RTN without expert data on MetaWorld. On LIBERO-10, both methods adapt using only online data. RTN uses approximately 5\% fewer training FLOPs than DSRL (Supp.~\ref{sec:impl_compute}).

\noindent\textbf{Evaluation.}
We evaluate each task over 200 episodes on MetaWorld and all 50 initial states on LIBERO-10, reporting success rates averaged equally across tasks. MetaWorld evaluations use matched environment and noise seeds across methods. Further evaluation details are provided in Supp.~\ref{sec:impl_eval}.

\noindent\textbf{Deployment noise.}
We evaluate mean-noise and sampled deployment without retraining. Mean-noise deployment uses $\mu_\phi(s)$ for RTN, $\tanh(\mu_\phi(s))$ for DSRL, and zero noise for $\pi_{0.5}$. For sampling, RTN scales its learned standard deviation by $\alpha=0.1$, DSRL retains its learned distribution and tanh squashing, and $\pi_{0.5}$ uses standard Gaussian noise. We selected RTN's scale using the deployment-noise sweep across a separate evaluation seed.

\subsection{Specialist Noise Actors}
\label{sec:single_task_experiments}

We first test how much RTN can improve a frozen base policy by learning a separate noise actor for each task. Across all 50 MetaWorld tasks, sampled RTN achieves 67.6\% average success, compared with 55.3\% for $\pi_{0.5}$ and 65.7\% for DSRL (Fig.~\ref{fig:specialist_results}). This gives a 12.3 percentage-point improvement over $\pi_{0.5}$ and a 1.9-point gain over DSRL, while keeping the generator's weights fixed.

RTN achieves the highest average success in three of the four difficulty groups. The largest gain occurs on the five very hard tasks, where RTN reaches 64.4\%, compared with 49.4\% for DSRL and 41.3\% for $\pi_{0.5}$. On stick-push, one of the examples in Fig.~\ref{fig:specialist_results}, RTN reaches 91.4\% success, compared with 31.9\% for DSRL and 20.0\% for $\pi_{0.5}$.

\subsection{Generalist Noise Actors}
\label{sec:generalist_experiments}

\begin{figure*}[t]
    \centering
    \includegraphics[width=\textwidth]{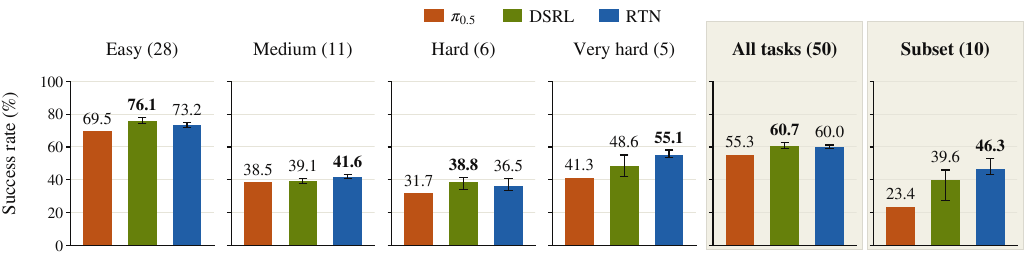}
    \caption{\textbf{Generalist noise actor on MetaWorld.} Success rate (\%) after 500k environment steps, by difficulty and over all 50 tasks, for one actor shared across all tasks. Each method uses its deployment noise for sampling, with 200 evaluation episodes per task. Values for DSRL and RTN are means over three training seeds; error bars show the range (minimum to maximum) across seeds. \emph{Subset}: a separate actor trained on the ten tasks of Supp.~\ref{sec:ten-task-pilot}.}
    \label{fig:generalist_metaworld}
\end{figure*}

\begin{table}[t]
    \centering
    \small
    \caption{\textbf{Effect of KL regularization.} Average success (\%) over all 50 MetaWorld specialist tasks, for one training run, with 200 evaluation episodes per task. \emph{Mean} uses mean-noise deployment; \emph{Sampled} uses $\alpha=0.1$. The default temperature is $\tau=2\times10^{-4}$.}
    \begin{tabular}{@{}lrr@{}}
        \toprule
        Training setting & Mean & Sampled \\
        \midrule
        Default KL penalty & 69.9 & 69.9 \\
        No KL penalty & 67.2 & 66.9 \\
        \bottomrule
    \end{tabular}
    \label{tab:kl_ablation_summary}
\end{table}

\begin{table}[t]
    \centering
    \small
    \caption{\textbf{Offline expert data.} Average success rate (\%) of RTN with and without offline expert transitions in the critic's training data, with 200 evaluation episodes per task. \emph{Mean} uses mean-noise deployment; \emph{Sampled} uses $\alpha=0.1$. The results are means over three training seeds; their standard deviations across seeds all lie between 1.0 and 2.0 percentage points.}
    \setlength{\tabcolsep}{4pt}
    \begin{tabular}{@{}lrrrr@{}}
        \toprule
        & \multicolumn{2}{c}{Mean} & \multicolumn{2}{c}{Sampled} \\
        \cmidrule(lr){2-3}\cmidrule(l){4-5}
        Setting & With & Without & With & Without \\
        \midrule
        Specialists (50 tasks) & 67.8 & 65.1 & 67.9 & 65.2 \\
        Generalist (50 tasks) & 60.1 & 60.3 & 60.0 & 60.1 \\
        \bottomrule
    \end{tabular}
    \label{tab:expert_ablation}
\end{table}

We next test whether RTN can improve a frozen base policy using a single noise actor shared across all tasks of a benchmark. On MetaWorld, sampled RTN reaches 60.0\% average success across 50 tasks, compared with 55.3\% for $\pi_{0.5}$ and 60.7\% for DSRL (Fig.~\ref{fig:generalist_metaworld}). RTN improves on $\pi_{0.5}$ by 4.7 percentage points and is 0.7 points below DSRL. 

RTN outperforms both baselines on the medium and very hard task groups. On the five very hard tasks, RTN reaches 55.1\% success, compared with 48.6\% for DSRL and 41.3\% for $\pi_{0.5}$. DSRL performs better on the easy and hard tasks, reaching 76.1\% and 38.8\% compared with RTN's 73.2\% and 36.5\%.

We also train generalists on a subset of ten MetaWorld tasks, drawn from the easy, medium and very hard groups, on which $\pi_{0.5}$ struggles. On this subset, $\pi_{0.5}$ alone reaches 23.4\% average success. RTN reaches 46.3\% with $\alpha=0.1$, compared with 39.6\% for DSRL (Fig.~\ref{fig:generalist_metaworld}, \emph{Subset}). Supp.~\ref{sec:ten-task-pilot} reports further results and ablation studies on these ten tasks.

On LIBERO-10, we evaluate adaptation without expert replay for either method. After 500k environment steps, RTN with $\alpha=0.1$ reaches 46.8\% average success, compared with 45.2\% for DSRL and 42.6\% for $\pi_{0.5}$ (Fig.~\ref{fig:generalist_libero}). These correspond to gains of 1.6 and 4.2 percentage points, respectively.

\subsection{Ablation Studies}
\label{sec:ablations_compute}

\noindent\textbf{Deployment noise scale.}
We test how noise affects performance while keeping the trained actors fixed. For RTN, we scale the learned standard deviations by $\alpha$, so that $\alpha=0$ uses the learned mean.

At $\alpha=0.1$, specialists reach 70.1\% average success and the generalist reaches 60.9\%, compared with 69.1\% and 61.1\% using the mean. Sampling from the full learned distribution reduces these scores to 59.8\% and 50.2\%, respectively (Fig.~\ref{fig:alpha_ablation}). These results favor deployment at the learned mean or with a reduced noise scale. For DSRL, the noise scale has little effect: across all five scales, its success varies by at most 0.4 percentage points in both settings (Supp.~\ref{sec:alpha_dsrl}). We therefore evaluate DSRL with its learned distribution ($\alpha=1$), as in its original deployment.

\noindent\textbf{KL regularization.}
Removing the KL penalty reduces average success across all 50 MetaWorld tasks from 69.9\% to 67.2\% with mean noise and from 69.9\% to 66.9\% at $\alpha=0.1$ (Table~\ref{tab:kl_ablation_summary}). KL regularization therefore improves sampled success by 3.0 percentage points in this comparison.

\noindent\textbf{Offline expert data.}
Removing expert transitions from RTN's critic training reduces MetaWorld specialist success from 67.8\% to 65.1\% with mean noise, and from 67.9\% to 65.2\% at $\alpha=0.1$ (Table~\ref{tab:expert_ablation}). For the MetaWorld generalist, the corresponding values change from 60.1\% to 60.3\% and from 60.0\% to 60.1\%. The no-expert variant uses only online transitions for adaptation. Expert demonstrations thus raise specialist success by 2.7 percentage points, whereas the 50-task generalist is unchanged within 0.2 points. 

\section{Related Work}
\label{sec:related_work}

\noindent\textbf{Noise-space robot adaptation.}
DSRL improves a frozen robot policy by learning which input noise to use~\cite{wagenmaker2025steering}. DSRL-SAC trains a noise-space critic from transitions that record the sampled noise. DSRL-NA also accepts transitions without recorded noise: it learns an action-space critic, then fits a noise-space critic to its predictions on generated noise--action pairs. Both variants require only forward calls to the generator. CANDO's noise-adaptation component instead propagates action-critic gradients through the frozen generator to learn noise corrections~\cite{gao2026cando}. FlowDAgger~\cite{murray2026flowdagger}, UniSteer~\cite{lu2026unisteer} and Flow Reversal Steering~\cite{tang2026flowreversal} invert the flow sampler to map human- or VLM-provided actions back to noise and train a noise policy on the recovered noise. RTN trains its noise actor directly from scalar action-critic scores using score-function gradients. It therefore needs only forward access to the generator and, like DSRL-NA, can use transitions without recorded noise. It does so without fitting an additional noise-space critic.

\noindent\textbf{Learning noise distributions.}
Image-generation methods also learn noise distributions while keeping the generator frozen. FIND fits a separate Gaussian for each prompt using policy gradients~\cite{chen2024find}. Noise PPO learns a prompt-conditioned Gaussian noise policy with a KL penalty toward the standard normal prior~\cite{miao2025noiseppo}. Noise Hypernetworks learns a reward-tilted noise distribution using reward gradients through the generator and an approximate noise-space KL penalty~\cite{eyring2025noise}. RTN uses an action-space critic to estimate future task return from replayed transitions through temporal-difference updates, providing the noise actor with scores for sequential decision-making.

\noindent\textbf{Reward tilting and inference.}
KL-regularized policy improvement reweights a reference policy according to return or value estimates~\cite{levine2018reinforcement}. Black-box variational inference fits tractable distributions to such targets using score-function gradients, without computing their normalizing constants~\cite{ranganath2014black}. Outsourced Diffusion Sampling transfers output reweighting to the generator's input noise and learns a diffusion sampler for the resulting target~\cite{venkatraman2025outsourced}. Noise Policy Optimization fits a flow-based noise policy to a reward-tilted target, using a variational bound as a surrogate for its log density~\cite{shin2026npo}. RTN fits a diagonal Gaussian to a target scored by a learned action-space critic. The Gaussian gives an exact log density and an analytic KL penalty, but limits the distributions the actor can represent.

\begin{figure}[t]
    \centering
    \includegraphics[width=\linewidth]{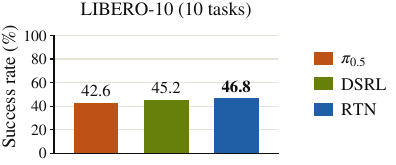}
    \caption{\textbf{Generalist noise actor on LIBERO-10.} Both RTN and DSRL adapt without expert replay. Success rate (\%) over ten tasks with one actor sampling the noise, from one training run after 500k environment steps and 50 evaluation episodes per task.}
    \label{fig:generalist_libero}
\end{figure}

\vspace{-2mm}
\section{Conclusion}
\label{sec:conclusion}

RTN adapts a frozen generative policy by learning a distribution over its input noise. We view this as an inference problem, where an action-space critic defines a reward-tilted target in noise space. An observation-conditioned Gaussian actor approximates this target using score-function updates, without differentiating through the generator or critic. Deployment requires one actor forward pass and one generator call per action chunk. On MetaWorld, task-specific RTN actors raise $\pi_{0.5}$'s average success from 55.3\% to 67.6\%, above the 65.7\% of DSRL-SAC. A single actor shared across tasks also improves $\pi_{0.5}$ on MetaWorld and LIBERO-10, though by less than the task-specific actors on MetaWorld (60.0\% versus 67.6\%).

\noindent\textbf{Limitations.} RTN depends on the accuracy of the critic and on the useful actions available through the frozen generator. A Gaussian actor may also be too restrictive to capture the target distribution. Under the evaluated budgets, shared actors achieve smaller gains than task-specific actors. Training requires multiple generator evaluations to collect candidate actions, which are reused across actor updates. Future work could explore more expressive noise actors, ways to reduce this collection cost, and better use of shared actors.

\clearpage
\section*{Acknowledgements}

This project was supported by the ELLIS Unit Amsterdam and by SURF
through access to the Snellius supercomputer. PMPC is supported by the Dutch Research Council (NWO) through the OpenBots project (Grant No. 20442, DOI: 10.61686/TYGTC51084), under the Applied and Engineering Sciences (TTW) research programme.

\section*{LLM Usage Statement}
We used LLMs to refine the wording
and grammar of author-written text throughout the main
body of the manuscript, assist with code generation,
generate Figures 1, 2, and 3, and write plotting code
for the experimental figures. LLMs were not used to
originate the research ideas or contributions of this
work. All LLM-generated code and figures were reviewed
by the authors and edited or approved as appropriate.
The authors take full responsibility for all submitted
content.
{
    \small
    \bibliographystyle{ieeenat_fullname}
    \bibliography{main}
}

\clearpage
\appendix
\numberwithin{equation}{section}
\addtocontents{toc}{\protect\setcounter{tocdepth}{1}}
\maketitlesupplementary
\renewcommand{\contentsname}{Contents}
\setcounter{tocdepth}{-1}
\tableofcontents
\section{Method Details}
\label{sec:method_details}

\subsection{Reward Tilting and the Frozen Sampler}
\label{sec:tilting_proof}

Fix an observation $s$, write $G_s(z)=G(s,z)$, and hold the real-valued function $Q(s,a)$ fixed. Let $G_s$ be measurable and deterministic, and let $\pi_{\mathrm{ref}}$ be the distribution of $G_s(z)$ for $z\sim p_0$. For $\tau>0$, define $w(a)=\exp(Q(s,a)/\tau)$. Then
\begin{equation}
    \begin{aligned}
        Z(s)&=\mathbb E_{a\sim\pi_{\mathrm{ref}}}[w(a)]\\
            &=\mathbb E_{z\sim p_0}[w(G_s(z))].
    \end{aligned}
    \label{eq:shared_normalizer}
\end{equation}
We assume $0<Z(s)<\infty$. The tilted action distribution is defined by reweighting $\pi_{\mathrm{ref}}$ by $w/Z(s)$, and 
\begin{equation}
    q^\star(z\mid s)=p_0(z) \frac{w(G_s(z))}{Z(s)}.
\end{equation}
Conditioning on $s$ is suppressed in expectations below.

For every bounded measurable test function $f$,
\begin{equation}
    \begin{aligned}
        \mathbb E_{q^\star}[f(G_s(z))]
        &=\frac{\mathbb E_{p_0}[w(G_s(z))f(G_s(z))]}{Z(s)}\\
        &=\frac{\mathbb E_{\pi_{\mathrm{ref}}}[w(a)f(a)]}{Z(s)}\\
        &=\mathbb E_{\pi^\star}[f(a)].
    \end{aligned}
    \label{eq:pushforward_test_function}
\end{equation}
Thus $G_s$ maps $q^\star$ exactly to $\pi^\star$. This proof does not require action densities, invertibility, or a continuous-time flow. It applies to the actual finite-step numerical sampler, including deterministic action extraction. Any additional sampling randomness must be included in $z$ for this deterministic formulation.

\subsection{The Fixed-Value Variational Objective}
\label{sec:variational_details}

For the identities below, assume additionally that $\mathbb E_{\pi_{\mathrm{ref}}}[w(a)|Q(s,a)|]<\infty$, and restrict candidate distributions to finite value expectations and finite reference KL. The statewise action objective is
\begin{equation}
    \begin{aligned}
        \mathcal F_s(\pi)
        &=\mathbb E_{\pi}[Q(s,a)]
          -\tau D_{\mathrm{KL}}(\pi\Vert\pi_{\mathrm{ref}})\\
        &=\tau\log Z(s)-\tau D_{\mathrm{KL}}(\pi\Vert\pi^\star).
    \end{aligned}
    \label{eq:action_variational_objective}
\end{equation}
The second equality follows by substituting the reweighting factor $w/Z(s)$ into the KL divergence. Consequently, $\pi^\star$ uniquely maximizes this objective over distributions absolutely continuous with respect to $\pi_{\mathrm{ref}}$, with optimum $\tau\log Z(s)$.

Likewise, substituting $\log(q^\star/p_0)=Q(s,G_s(z))/\tau-\log Z(s)$ gives, for $Q=Q_\psi$,
\begin{equation}
    \begin{aligned}
        &\tau D_{\mathrm{KL}}(q_\phi\Vert q^\star)\\
        &\quad=\tau\mathcal R_\phi(s)
          -\mathbb E_{q_\phi}[Q_\psi(s,G_s(z))]\\
        &\qquad+\tau\log Z(s)\\
        &\quad=-\mathcal J_s(\phi)+\tau\log Z(s),
    \end{aligned}
    \label{eq:variational_objective}
\end{equation}
where $\mathcal R_\phi(s)=D_{\mathrm{KL}}(q_\phi(\cdot\mid s)\Vert p_0)$. Dividing by $\tau$ identifies $\mathcal J_s(\phi)/\tau$ as an ELBO on $\log Z(s)$~\cite{neumann2011variational,vandemeent2016blackbox}, with gap $D_{\mathrm{KL}}(q_\phi\Vert q^\star)$. The unrestricted noise objective therefore has the same optimum, attained at $q^\star$, whose induced actions follow $\pi^\star$ even when $G_s$ is noninvertible. A Gaussian family generally cannot attain this optimum. These are fixed-$Q$, statewise identities, not a guarantee of monotonic task-return improvement with an approximate, changing critic.

\subsection{KL Control and the Gaussian Regularizer}
\label{sec:kl_details}

Applying the same sampler to two noise distributions cannot increase their KL divergence. In particular,
\begin{equation}
    D_{\mathrm{KL}}\!\left(
        \pi_\phi(\cdot\mid s)\Vert\pi_{\mathrm{ref}}(\cdot\mid s)
    \right)\leq\mathcal R_\phi(s).
    \label{eq:action_kl_bound}
\end{equation}
To see this, let $\ell(z)=q_\phi(z\mid s)/p_0(z)$. Under $z\sim p_0$ and $a=G_s(z)$, the induced action likelihood ratio is $r(a)=\mathbb E[\ell(z)\mid a]$. Conditional Jensen gives $\mathbb E[r(a)\log r(a)]\leq\mathbb E[\ell(z)\log\ell(z)]$, which is Eq.~\eqref{eq:action_kl_bound}. A bijection with measurable inverse preserves the likelihood ratio and yields equality. The same argument gives $D_{\mathrm{KL}}(\pi_\phi\Vert\pi^\star)\leq D_{\mathrm{KL}}(q_\phi\Vert q^\star)$.

For the diagonal Gaussian actor and standard normal prior,
\begin{equation}
    \mathcal R_\phi(s)=\frac12\sum_{j}
    \left(\mu_{\phi,j}^2+\sigma_{\phi,j}^2
    -1-\log\sigma_{\phi,j}^2\right),
    \label{eq:gaussian_kl}
\end{equation}
where $\mu_{\phi,j}$ and $\sigma_{\phi,j}>0$ are evaluated at $s$. This regularizer and its gradient require no generator or critic evaluation.

\subsection{Separating Score and Actor Approximation}
\label{sec:two_approximation_details}

When the desired task score $F(s,a)$ is not directly available, a learned critic $Q_\psi(s,a)$ introduces the first approximation. Its scores implicitly define an estimated target alongside the ideal one:
\begin{equation}
    \begin{aligned}
        \pi_F^\star(a\mid s)&\propto\pi_{\mathrm{ref}}(a\mid s)e^{F(s,a)/\tau},\\
        \pi_\psi^\star(a\mid s)&\propto\pi_{\mathrm{ref}}(a\mid s)e^{Q_\psi(s,a)/\tau}.
    \end{aligned}
    \label{eq:critic_and_ideal_tilts}
\end{equation}
Learning $Q_\psi$ changes this target without updating the generator or explicitly fitting a new action distribution. As score error decreases, the estimated tilt can approach the ideal tilt. If the desired score is already available exactly, this first approximation is absent.

The second approximation is the actor's fit to the estimated target. Eq.~\eqref{eq:tilted_noise_target} defines a corresponding noise distribution $q_\psi^\star$ whose image through $G$ is exactly $\pi_\psi^\star$. The actor $q_\phi$ approximates this noise target, amortizing the work of finding useful noise into a learned sampling rule. Its generated actions therefore approximate the critic-defined tilt. Improving the critic changes the target; improving the actor changes how closely the deployed policy follows it.

Our critic estimates future task return. It amortizes return estimation from transitions, while the actor amortizes sampling from its induced target. The IQL updates from Sec.~\ref{sec:rl_background} do not directly evaluate the current actor, and convergence to an ideal return function is not assumed. 

\subsection{Gradient Estimation}
\label{sec:estimator_details}

Fix $s$ and the critic parameters, and let $v_i$ and $b_i$ be as in Eq.~\eqref{eq:method_loo_baseline}. Under differentiability and integrability conditions allowing differentiation under the expectation, the score-function identity gives the value gradient~\cite{williams1992simple}. Since $b_i$ depends only on the other samples, it is independent of $z_i$, and the score has zero expectation,
\begin{equation}
    \begin{aligned}
        &\mathbb E\!\left[b_i\nabla_\phi\log q_\phi(z_i\mid s)\right]\\
        &\qquad=\mathbb E[b_i]\,
        \mathbb E\!\left[\nabla_\phi\log q_\phi(z_i\mid s)\right]=0.
    \end{aligned}
    \label{eq:baseline_unbiasedness}
\end{equation}
Adding the exact gradient $-\tau\nabla_\phi\mathcal R_\phi(s)$ therefore makes Eq.~\eqref{eq:actor_gradient} unbiased for $\nabla_\phi\mathcal J_s$, with replay observations held fixed. Unbiasedness does not imply that the baseline always reduces variance.

For cached candidates drawn from a fixed collecting actor $q_{\mathrm{old}}$, the identity $q_{\mathrm{old}}(z\mid s)w_\phi(z,s)=q_\phi(z\mid s)$ expresses the objective in Eq.~\eqref{eq:actor_objective} as
\begin{equation}
    \begin{aligned}
        \mathcal J_s(\phi)
        &=\mathbb E_{z\sim q_{\mathrm{old}}(\cdot\mid s)}
          \bigl[w_\phi(z,s)Q_\psi(s,G(s,z))\bigr]\\
        &\quad-\tau\mathcal R_\phi(s),
    \end{aligned}
    \label{eq:actor_objective_is}
\end{equation}
provided $q_{\mathrm{old}}$ covers the support of $q_\phi$, which holds for Gaussian actors with positive standard deviations. Differentiating gives Eq.~\eqref{eq:method_actor_gradient_is}. The baseline still contributes zero in expectation: all $K$ candidates come from the same $q_{\mathrm{old}}$ and $b_i$ depends only on $z_j$ for $j\neq i$, so
\begin{equation}
    \begin{aligned}
        &\mathbb E_{q_{\mathrm{old}}}\!\left[w_\phi(z_i,s)\,b_i\nabla_\phi\log q_\phi(z_i\mid s)\right]\\
        &\qquad=\mathbb E[b_i]\,
        \mathbb E_{q_\phi}\!\left[\nabla_\phi\log q_\phi(z_i\mid s)\right]=0.
    \end{aligned}
    \label{eq:baseline_unbiasedness_is}
\end{equation}
Eq.~\eqref{eq:method_actor_gradient_is} is therefore unbiased for a fixed collecting actor and critic; the clipped implementation is given in Sec.~\ref{sec:impl_rtn}.

In an automatic-differentiation implementation, detach $z_i$, $v_i$, and $b_i$, and evaluate $\log q_\phi(\operatorname{sg}[z_i]\mid s)$ even when the samples were obtained by reparameterization. No pathwise derivative through $G_s$ or the critic is needed.

\subsection{Gibbs Interpretation and Temperature}
\label{sec:temperature_details}

Figure~\ref{fig:gibbs_principle} illustrates exponential reweighting of a reference distribution. With a standard normal prior, $q^\star$ is a Gibbs distribution with dimensionless energy $\|z\|^2/2-Q(s,G_s(z))/\tau$. Its reverse-KL approximation is a variational free-energy problem, connecting the statewise update to statistical mechanics and inference-based control~\cite{jaynes1957information,levine2018reinforcement}.

If $Q$ is bounded, $\tau\to\infty$ recovers the reference distribution. As $\tau\downarrow0$, $\pi^\star$ concentrates on actions whose values are arbitrarily close to $M=\operatorname*{ess\,sup}_{a\sim\pi_{\mathrm{ref}}}Q(s,a)$: for every $\epsilon>0$, its probability of $Q(s,a)\leq M-\epsilon$ tends to zero. This concerns values available under the reference, not unconstrained global maximization or convergence to a particular action. A restricted Gaussian approximation need not inherit these limits.

\subsection{Reweighted Candidates and Their Limits}
\label{sec:candidate_details}

Draw $N$ independent candidates $z_i\sim p_0$, set $a_i=G_s(z_i)$, and select index $I$ with probability proportional to $w(a_i)$. At fixed $\tau>0$, the conditional expectation of any bounded test function is
\begin{equation}
    \begin{aligned}
        \mathbb E[f(a_I)\mid a_{1:N}]
        &=\frac{\sum_{i=1}^N w(a_i)f(a_i)}{\sum_{i=1}^N w(a_i)}\\
        &\xrightarrow[N\to\infty]{\mathrm{a.s.}}
        \mathbb E_{\pi^\star}[f(a)].
    \end{aligned}
    \label{eq:weighted_candidate_limit}
\end{equation}
The strong law applies because $\mathbb E_{\pi_{\mathrm{ref}}}[w]=Z(s)<\infty$ and $f$ is bounded. Bounded convergence also gives convergence of the unconditional expectation. Finite-$N$ weighted selection is generally an approximation, not an exact tilted sample.

For a fixed realized candidate set with finite values, the different limit $\tau\downarrow0$ selects a maximal-value candidate, splitting probability uniformly across tied maximizing indices. This is best-of-$N$ selection among the sampled actions. It should not be identified with the fixed-temperature, infinite-candidate limit above; neither statement makes finite-$N$ selection an exact sampler for $\pi^\star$. Supp.~\ref{sec:test_time_guidance} compares RTN with this best-of-$N$ selection, using the critic trained in each RTN run; it requires $N$ generator calls per chunk at deployment, whereas RTN makes one.

\subsection{Training Algorithm}
\label{sec:algorithm_details}

Algorithm~\ref{alg:rtn} outlines the training procedure. Each iteration updates the state-value function and critic with IQL (Sec.~\ref{sec:rl_background}) and then updates the noise actor by maximizing the clipped objective on cached samples (Eq.~\eqref{eq:impl_ppo}). During collection, the actor draws $K$ noise samples at every visited state and the generator decodes all of them; the first chunk is executed, and all $K$ candidates are cached with their log probabilities and reused in later actor updates without new generator calls.

\begin{algorithm}[t]
    \caption{Reward-Tilted Noise}
    \label{alg:rtn}
    \small
    \begin{algorithmic}[1]
        \Require Frozen $G$, prior $p_0$, $\tau>0$, $K\geq2$
        \State Initialize $q_\phi$, $Q_\psi$, $V_\nu$, and $\bar\psi\gets\psi$
        \State Initialize replay $\mathcal D$ with expert transitions, if available
        \State Initialize candidate cache $\mathcal Z$
        \For{each training iteration}
            \State Sample $z_i\sim q_\phi(\cdot\mid s)$, $i=1,\ldots,K$
            \State $a_i\gets G(s,z_i)$, $\ell_i\gets\log q_\phi(z_i\mid s)$
            \State Cache $(z_i,a_i,\ell_i)_{i=1}^K$ for $s$ in $\mathcal Z$
            \State Execute $a_1$; add the transition to $\mathcal D$
            \State Sample a minibatch $\mathcal B$ from $\mathcal D$
            \State Update $V_\nu$ and $Q_\psi$ on $\mathcal B$ with IQL
            \State $\bar\psi\gets(1-\rho)\bar\psi+\rho\psi$
            \State Sample actor states $\mathcal B_\pi$ from recent online replay
            \For{each state $s\in\mathcal B_\pi$}
                \State Retrieve $(z_i,a_i,\ell_i)_{i=1}^K$ from $\mathcal Z$
                \State $v_i\gets Q_\psi(s,a_i)$
                \State $b_i\gets(K-1)^{-1}\sum_{j\neq i}v_j$
                \State $w_i\gets\exp\bigl(\log q_\phi(z_i\mid s)-\ell_i\bigr)$
            \EndFor
            \State Update $\phi$ with Eq.~\eqref{eq:impl_ppo}, averaged over $\mathcal B_\pi$
            \Statex \hspace{\algorithmicindent}\textit{(detach $z_i$, $v_i$, $b_i$)}
        \EndFor
    \end{algorithmic}
\end{algorithm}

\subsection{Deployment Noise Scale}
\label{sec:alpha_theory}

To interpret inference-time noise scaling, consider the theoretical objective
\begin{equation}
    \begin{aligned}
        \mathcal J_{s,\alpha}(q)
        &=\mathbb E_q[Q_\psi(s,G_s(z))]\\
        &\quad-\frac{\tau}{2}\mathbb E_q[\|z\|^2]
        +\alpha^2\tau\,\mathcal H(q),
    \end{aligned}
    \label{eq:tempered_objective}
\end{equation}
where $\mathcal H$ denotes differential entropy. At $\alpha=1$, the value used in training, this objective equals the actor objective of Eq.~\eqref{eq:actor_objective} up to an additive constant, as $p_0=\mathcal N(0,I)$. Maximizing it therefore minimizes $D_{\mathrm{KL}}(q\Vert q^\star)$ to the reward-tilted noise target $q^\star$ of Eq.~\eqref{eq:tilted_noise_target}. For general $\alpha>0$, the unrestricted optimizer is
\begin{equation}
    \begin{aligned}
        q_\alpha^\star(z\mid s)
        &\propto [q^\star(z\mid s)]^{1/\alpha^2}\\
        &\propto
        \exp\!\left(
        \frac{Q_\psi(s,G_s(z))-\frac{\tau}{2}\|z\|^2}
        {\alpha^2\tau}
        \right).
    \end{aligned}
    \label{eq:tempered_target}
\end{equation}
Thus, $\alpha$ controls the effective temperature $T_\alpha=\alpha^2\tau$: reducing it lowers the entropy bonus while preserving the quadratic prior penalty and the target's modes. Equivalently, this is a reward tilt with temperature $\alpha^2\tau$ relative to the narrower prior $\mathcal N(0,\alpha^2I)$, rather than a temperature change with the original prior held fixed.

We vary $\alpha$ only at inference. After training, the actor parameters remain fixed, and scaling its standard deviation produces
\begin{equation}
    \begin{aligned}
        q_{\phi,\alpha}(z\mid s)
        &=\mathcal N\!\left(\mu_\phi(s),\operatorname{diag}(\alpha^2\sigma_\phi^2(s))\right)\\
        &\propto q_\phi(z\mid s)^{1/\alpha^2}.
    \end{aligned}
\end{equation}
This exactly tempers the learned Gaussian and recovers $q_\alpha^\star$ when $q_\phi=q^\star$; with an imperfect fit, it need not optimize the theoretical objective above. As $\alpha\to0$, inference concentrates at the learned mean, also the Gaussian's mode, and produces $G_s(\mu_\phi(s))$. Scaling therefore changes the deployed action distribution without retraining, but does not guarantee selection of a mode of the true target or a highest-value action.

\section{Implementation Details}
\label{sec:implementation_details}

Table~\ref{tab:hyperparameters} lists the hyperparameters of RTN. Unless stated otherwise, values refer to the specialist MetaWorld runs.

\begin{table*}[t]
    \centering
    \small
    \caption{\textbf{Hyperparameters of RTN.} Specialist MetaWorld runs; differences for generalists and LIBERO-10 are given in parentheses.}
    \setlength{\tabcolsep}{6pt}
    \begin{tabular}{@{}p{0.27\textwidth}p{0.68\textwidth}@{}}
        \toprule
        \multicolumn{2}{@{}l}{\textit{Generator and environment}} \\
        Generator & RLinf $\pi_{0.5}$ SFT checkpoints, frozen; Euler sampler with $N=5$ (LIBERO: 10) steps \\
        Chunk length $T$ = executed steps $H$ & 5 (LIBERO: 10) \\
        Episode limit & 150 steps (LIBERO: 520 steps) \\
        Noise dimension $d_z$ & 32, repeated over the $T$ chunk steps \\
        Discount $\gamma$ per step & 0.999 ($\gamma_c=\gamma^H$); success is terminal, time limits bootstrap \\
        Environment steps & 50k per specialist; 500k per generalist (MetaWorld and LIBERO-10) \\
        \midrule
        \multicolumn{2}{@{}l}{\textit{Networks}} \\
        Observation encoder & CNN on $64\times64$ RGB + proprioception + instruction embedding (86-d; LIBERO 90-d) \\
        Actor & MLP $3\times128$ (generalist: $3\times1449$); outputs Gaussian $\mu=3\tanh(\cdot/3)$, $\log\sigma\in[-20,2]$ \\
        Critic & 10 heads, $3\times128$ + LayerNorm (generalist: $3\times540$), input: executed action chunk \\
        Value function & $3\times128$ + LayerNorm (generalist: $3\times1454$) \\
        Parameters (actor / critic / value) & 1.09M / 1.51M / 1.08M (generalist: 5.46M / 7.50M / 5.40M) \\
        \midrule
        \multicolumn{2}{@{}l}{\textit{Learning}} \\
        Reward & 1 at success, else 0 \\
        Critic objective & IQL~\cite{kostrikov2022offline}, expectile $\beta=0.7$, $V$ onto mean of target heads \\
        Actor objective & Eq.~\eqref{eq:impl_ppo}: $K=64$, leave-one-out baseline, PPO clip~\cite{schulman2017proximal} $\epsilon=0.2$, log-ratio cap 20 \\
        Regularization & KL to $\mathcal N(0,I)$, $\tau=2\times10^{-4}$ \\
        Learning rates & actor $10^{-4}$, critic $3\times10^{-4}$, value $3\times10^{-4}$ \\
        Optimizer, gradient clipping & Adam, no weight decay; norm 1.0 \\
        Batch size & 256 (critic: 128 online + 128 expert on MetaWorld, 256 online on LIBERO); actor: 256 states $\times$ 64 candidates \\
        Updates & 2 critic updates per transition; 8 actor updates per episode \\
        Warm-up & 500 transitions collected by the initial actor \\
        Target update rate $\rho$ & 0.005 \\
        Replay & all episodes; actor draws from newest 160 online episodes per task \\
        Offline data & 48 expert demonstrations per task (LIBERO: none) \\
        \bottomrule
    \end{tabular}
    \label{tab:hyperparameters}
\end{table*}

\subsection{Generator and Environments}
\label{sec:impl_generator}

\noindent\textbf{Generator.}
On MetaWorld, $G$ is the $\pi_{0.5}$ checkpoint released by RLinf, fine-tuned on LeRobot's MetaWorld demonstrations of all 50 tasks. On LIBERO-10, it is RLinf's few-shot $\pi_{0.5}$ checkpoint for LIBERO. The generator receives $224\times224$ camera images and the task instruction, without proprioception. It produces chunks of $T=5$ (MetaWorld) or $T=10$ (LIBERO) actions by integrating its velocity field with 5 (MetaWorld) or 10 (LIBERO) Euler steps from the input noise. The robot executes each chunk in full, so $H=T$, and the chunk stops early only on success or at the time limit.

\noindent\textbf{Noise parameterization.}
RTN's actor, like DSRL-SAC, outputs a single 32-dimensional noise vector, which is repeated over the $T$ steps of the chunk to form the generator's input noise. Log densities and the KL penalty of Eq.~\eqref{eq:gaussian_kl} are computed over these 32 dimensions, so $d_z=32$.

\noindent\textbf{Environments.}
On MetaWorld we use the v2 tasks, rendering the \texttt{corner2} camera at $480 \times 480$ as in the LeRobot MetaWorld dataset $\pi_{0.5}$ was fine-tuned on. Object and goal positions are randomized at every reset, and an episode lasts at most 150 steps and ends at the first successful step. On LIBERO-10, $\pi_{0.5}$ receives the third-person and wrist cameras; an episode lasts at most 520 steps after 10 uncounted settling steps and ends when the task's goal predicates hold.

\subsection{Observations and Expert Data}
\label{sec:impl_encoder}

\noindent\textbf{Observation encoder.}
The actor, critic and value function each have their own encoder, trained from scratch. We use this design to match DSRL’s observation-processing architecture. A $64\times64$ RGB camera image passes through four $3\times3$ convolutions with 32 channels and a linear projection to 50 dimensions, followed by LayerNorm and a tanh. The result is concatenated with the raw proprioceptive state (4 values on MetaWorld, 8 on LIBERO) and a learned 32-dimensional byte-level embedding of the task instruction. We use no image augmentation.

\noindent\textbf{Expert data.}
On MetaWorld, the offline transitions come from the same LeRobot demonstrations the generator was fine-tuned on, with 48 of the 50 demonstrations per task used for training; the last two are held out for validation. Each transition holds the next $H$ demonstration actions and a reward of 1 on the final frame of a successful demonstration. Specialists use only their own task's demonstrations. The variant without expert data trains on online transitions only. On LIBERO-10, we use no expert data.

\subsection{RTN}
\label{sec:impl_rtn}

\noindent\textbf{Networks.}
The actor is an MLP with three hidden layers that predicts a mean and a log standard deviation for each noise dimension. The mean is bounded to $(-3,3)$ by $\mu_\phi=3\tanh(\cdot/3)$, which is close to the identity near zero, and the log standard deviation is clipped to $[-20,2]$. Its output layer is initialized randomly near zero, so the actor starts close to the prior $\mathcal N(0,I)$. The critic is an ensemble of 10 heads on one encoder that score the executed chunk in the generator's normalized action space. The value function uses the same architecture as one critic head, without the action input. Generalists increase the network widths to give approximately five times as many parameters as the specialist networks.

\noindent\textbf{Critic.}
The reward is 1 at the step that reaches success and 0 otherwise. Success is terminal; a time-limit truncation bootstraps from the last observation. Each critic update first fits $V_\nu$ by expectile regression onto the mean of the target heads at the executed action, then regresses every head onto the target $y$ of Eq.~\eqref{eq:critic_target}, and finally updates the slowly moving target critic by Polyak averaging, $\bar\psi\leftarrow(1-\rho)\bar\psi+\rho\psi$ (Table~\ref{tab:hyperparameters}).

\noindent\textbf{Noise cache.}
At every decision, the actor draws $K=64$ noise samples and the generator decodes all of them. The robot executes the first chunk, and all 64 triples $(z_i,a_i,\ell_i)$, with $\ell_i=\log q_\phi(z_i\mid s)$, are stored with the observation. This cache is filled once per visited state and never redrawn. Actor batches draw states from each task's newest 160 episodes; expert states enter only the critic.

\noindent\textbf{Actor update.}
For each state, the current critic scores the cached chunks with the mean of its heads, giving the scores $v_i$ and leave-one-out baselines $b_i$ of Eq.~\eqref{eq:method_loo_baseline}. The importance weights $w_i=w_\phi(z_i,s)$ of Eq.~\eqref{eq:noise_importance_weight} are computed from the log density $\ell_i$ stored at collection as $w_i=\exp(\min\{\log q_\phi(z_i\mid s)-\ell_i,20\})$. The actor maximizes the PPO clipped surrogate~\cite{schulman2017proximal}
\begin{equation}
    \begin{aligned}
        \mathcal J_{\mathrm{clip}}(\phi)
        &=\frac{1}{|\mathcal B|}\sum_{s\in\mathcal B}\biggl[\frac1K\sum_{i=1}^K
          \min\Bigl\{w_i(v_i-b_i),\\
        &\qquad\operatorname{clip}(w_i,1-\epsilon,1+\epsilon)\,(v_i-b_i)\Bigr\}
          -\tau\mathcal R_\phi(s)\biggr],
    \end{aligned}
    \label{eq:impl_ppo}
\end{equation}
with $\epsilon=0.2$. Its gradient equals the importance-weighted estimator of Eq.~\eqref{eq:method_actor_gradient_is}, averaged over $\mathcal B$, except that a candidate's term is set to zero when clipping is active, that is, when $v_i-b_i>0$ and $w_i>1+\epsilon$, or $v_i-b_i<0$ and $w_i<1-\epsilon$. Gradients pass only through $\log q_\phi(z_i\mid s)$ and the KL term $\mathcal R_\phi$.

\noindent\textbf{Schedule.}
Each new transition triggers two critic updates, and each episode is followed by eight actor updates. Both start once the replay holds 500 transitions. Generalists collect one episode per task in each round and keep these update ratios.

\subsection{Evaluation}
\label{sec:impl_eval}

We evaluate the final checkpoint of every run, without checkpoint selection. RTN samples $z\sim\mathcal N\bigl(\mu_\phi(s),\operatorname{diag}(\alpha^2\,\sigma^2_\phi(s))\bigr)$, repeated over the chunk. $\pi_{0.5}$ samples from $\mathcal N(0,\alpha^2 I)$ independently for every entry of the $T\times32$ chunk. On MetaWorld, every method faces the same 200 initial configurations and noise seeds per task. On LIBERO-10, episode $i$ of a task starts from LIBERO's $i$-th fixed initial state ($i=0,\dots,49$). Task averages weight tasks equally.

\subsection{Compute}
\label{sec:impl_compute}

All runs used NVIDIA H100 GPUs. We estimate training compute from the generator's prefix and denoising passes and the learner's forward and backward passes, excluding simulation and rendering. RTN decodes 64 chunks per decision but performs few learner updates; DSRL decodes one chunk per decision but performs 20 updates per transition. For a specialist run of 50,000 steps, the estimates are 63 PFLOP for RTN and 67 PFLOP for DSRL.

\section{Additional Experimental Results}
\label{sec:additional_results}

This appendix expands the results of Sec.~\ref{sec:experiments}. Sec.~\ref{sec:task_results} lists per-task success rates for the MetaWorld specialists and generalist, and for the LIBERO-10 generalist. Sec.~\ref{sec:specialist_seeds} compares the specialists under all three deployment settings, and Sec.~\ref{sec:alpha_dsrl} repeats the deployment-noise sweep for DSRL. Unless stated otherwise, results use 200 evaluation episodes per task on MetaWorld and 50 on LIBERO-10.

\subsection{Task-Level Results}
\label{sec:task_results}
\label{sec:specialist_task_results}
\label{sec:generalist_task_results}

Table~\ref{tab:metaworld_tasks} lists per-task success rates on all 50 MetaWorld tasks for the specialists and the generalist, and Table~\ref{tab:generalist_libero_tasks} does the same for the LIBERO-10 generalist. Each table reports mean-noise deployment, sampling with $\alpha=0.1$, and sampling from the full learned distribution ($\alpha=1$). These are the per-task results behind Figs.~\ref{fig:specialist_results}, \ref{fig:generalist_metaworld}, and~\ref{fig:generalist_libero}.

\noindent\textbf{MetaWorld specialists.}
In the main deployment setting, RTN at $\alpha=0.1$ improves over $\pi_{0.5}$ on 34 tasks and lowers its success on 12, by at most 10.8 percentage points (box-close). RTN's largest gains over DSRL are on stick-push (+59.5), push-back (+29.5), dial-turn (+24.3), plate-slide-back-side (+22.2), sweep-into (+17.1), and reach (+17.0). DSRL's largest advantages are on bin-picking (+24.4), assembly (+21.7), reach-wall (+16.2), and door-unlock (+12.5).

Both adaptation methods gain most where $\pi_{0.5}$ rarely succeeds. On the 15 tasks where $\pi_{0.5}$ succeeds in at most 25\% of sampled episodes, RTN averages 41.3\%, DSRL 35.0\%, and $\pi_{0.5}$ 12.3\%. On the 16 tasks where $\pi_{0.5}$ reaches at least 90\%, all three average about 98\%. Pick-out-of-hole remains essentially unsolved: no method exceeds 2.7\% success on it in any deployment setting.

The deployment columns show RTN's sensitivity to sampling noise task by task. Relative to mean noise, sampling from the full learned distribution lowers RTN's success on 42 of the 50 tasks, and reduces its average from 67.6\% to 57.9\%. At $\alpha=0.1$, every task stays within 2.0 points of its mean-noise value. DSRL's average changes by at most 0.1 points across the three settings.

\noindent\textbf{MetaWorld generalist.}
RTN at $\alpha=0.1$ improves over $\pi_{0.5}$ on 23 tasks and lowers its success on 21, by at most 23.5 percentage points (peg-unplug-side). Against DSRL, RTN is higher on 22 tasks, lower on 23, and tied on five. RTN's largest gains are on stick-push (+28.8), sweep (+28.6), bin-picking (+12.3), and reach-wall (+10.3). DSRL leads most on handle-pull (+24.3), plate-slide-back (+24.2), faucet-close (+23.3), and peg-unplug-side (+20.5). Relative to mean noise, sampling from the full learned distribution lowers the generalist's success on 40 of the 50 tasks, by up to 55.2 points on sweep, as for the specialists.

\noindent\textbf{LIBERO-10 generalist.}
RTN's average advantage comes from the two moka-pot tasks (tasks 3 and 9; +12.0 and +16.0 over DSRL) and soup and cheese in basket (task 8, +14.0), while DSRL leads on two mugs on two plates (task 5, +14.0) and bowl in drawer (task 4, +8.0). No method solves book in caddy (task 6) in any setting.

\subsection{Specialist Results for All Deployment Settings}
\label{sec:specialist_seeds}

\begin{figure*}[t]
    \centering
    \includegraphics[width=\linewidth]{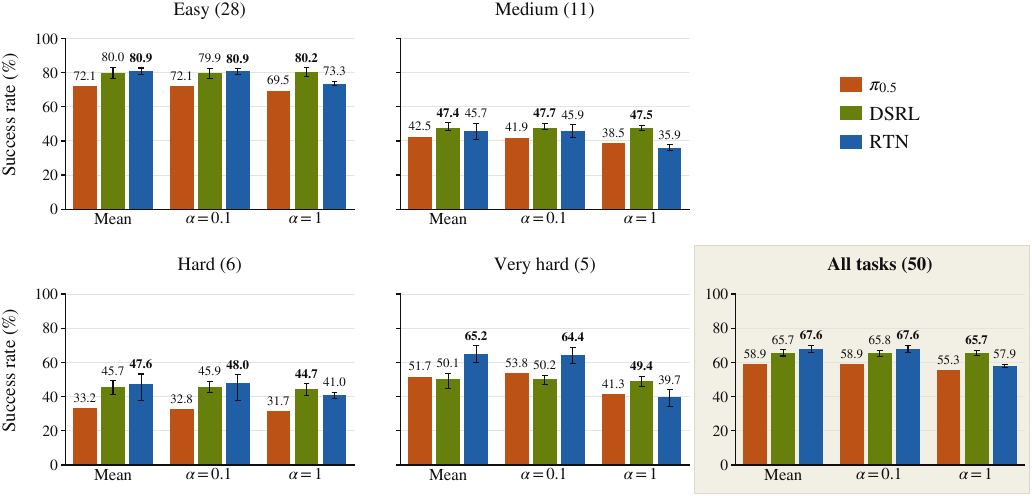}
    \caption{\textbf{Specialist results for all deployment settings.} Average success (\%) of the MetaWorld specialists per difficulty group and over all 50 tasks, with 200 evaluation episodes per task. DSRL and RTN bars give the mean over five training seeds; error bars show the range (minimum to maximum) across seeds. \emph{Mean} uses $\mu_\phi(s)$ for RTN, $\tanh(\mu)$ for DSRL, and $z=0$ for $\pi_{0.5}$. For \emph{$\alpha=0.1$}, RTN and DSRL scale their learned standard deviations by 0.1, and $\pi_{0.5}$ samples from $\mathcal N(0,0.1^2 I)$. \emph{$\alpha=1$} draws from each method's full learned distribution and from $\mathcal N(0,I)$ for $\pi_{0.5}$.}
    \label{fig:specialist_sampling}
\end{figure*}

Figure~\ref{fig:specialist_sampling} compares the specialists under all three deployment settings, mean noise, $\alpha=0.1$, and the full learned distribution ($\alpha=1$), for each difficulty group and for all 50 tasks, averaged over five training seeds. Compared at the same setting, RTN leads DSRL by 1.9 points with mean noise and 1.8 points at $\alpha=0.1$. Reducing the noise also helps $\pi_{0.5}$, which reaches 58.9\% with zero noise or $\mathcal N(0,0.1^2I)$ against 55.3\% with $\mathcal N(0,I)$. This gain is much smaller than that of the learned actors: with mean noise, RTN and DSRL exceed zero-noise $\pi_{0.5}$ by 8.7 and 6.8 points, so neither method merely learns to shrink the noise. With the full learned distribution, RTN drops to 57.9\%, below DSRL in every difficulty group and below $\pi_{0.5}$ on the medium and very hard tasks, whereas DSRL changes by at most 0.1 points across the three settings. Across seeds, RTN varies most on the hard tasks (37.8\% to 52.8\% at $\alpha=0.1$), mainly because some seeds solve assembly while others stay below $\pi_{0.5}$ on it.

\subsection{Deployment Noise Scale for DSRL}
\label{sec:alpha_dsrl}

\begin{figure}[t]
    \centering
    \includegraphics[width=\linewidth]{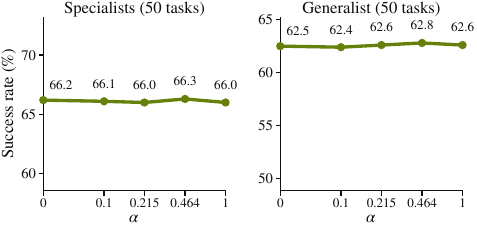}
    \caption{\textbf{Deployment noise scale for DSRL.} DSRL's average success rate (\%) over the 50 MetaWorld tasks when its learned standard deviation is scaled by $\alpha$ before the tanh operation. Results are shown for the specialists and the generalist, each from one training run, with 200 evaluation episodes per task drawn with a different evaluation seed than in Figs.~\ref{fig:specialist_results} and~\ref{fig:generalist_metaworld}. $\alpha=0$ uses $\tanh(\mu)$ and $\alpha=1$ the learned distribution, the setting reported in the main text. The $\alpha$ values are those of Fig.~\ref{fig:alpha_ablation}.}
    \label{fig:alpha_ablation_dsrl}
\end{figure}

Figure~\ref{fig:alpha_ablation_dsrl} repeats the deployment-noise sweep of Fig.~\ref{fig:alpha_ablation} for DSRL, scaling its learned standard deviation by $\alpha$ before the tanh operation. DSRL's success shows no clear relationship with $\alpha$. Across the five scales, the specialists' average varies between 66.0\% and 66.3\% and the generalist's between 62.4\% and 62.8\%. The learned distribution ($\alpha=1$) reaches 66.0\% for the specialists and 62.6\% for the generalist, 0.3 and 0.2 points below the best scale. Since all scales lie within 0.4 points of each other, we report DSRL with its learned distribution ($\alpha=1$) throughout the main text. Evaluating DSRL with its learned distribution also corresponds to its original deployment~\cite{wagenmaker2025steering}. RTN, in contrast, loses about 10 points between $\alpha=0.1$ and $\alpha=1$ in both settings (Fig.~\ref{fig:alpha_ablation}), so a smaller $\alpha$ clearly improves RTN at inference. 

\setlength{\textfloatsep}{12pt plus 2pt minus 4pt}
\setlength{\dbltextfloatsep}{12pt plus 2pt minus 4pt}
\setlength{\floatsep}{8pt plus 2pt minus 2pt}
\setlength{\dblfloatsep}{8pt plus 2pt minus 2pt}
\section{Ten-Task Diagnostics}
\label{sec:ten-task-pilot}

We use a mixed-difficulty subset of ten MetaWorld tasks for additional experiments: three easy tasks (door-lock, faucet-close, plate-slide-back), four medium tasks (basketball, bin-picking, box-close, peg-insert-side), and three very hard tasks (pick-place-wall, shelf-place, stick-push). On all of these tasks, the base model $\pi_{0.5}$ tends to struggle.

\subsection{Reference Results on the Ten Tasks}
\label{sec:ten_task_specialists}
\label{sec:ten_task_generalists}

We report RTN, DSRL and $\pi_{0.5}$ on the ten tasks as a reference for the diagnostics in the following sections, for task-specific noise actors (specialists) and for one noise actor shared across the ten tasks (generalist).

\begin{table*}[t]
    \centering
    \small
    \caption{\textbf{Reference results on the ten tasks.} Average success (\%) over the ten tasks, mean $\pm$ standard deviation over training seeds (five for the specialists, three for the generalist), with 200 evaluation episodes per task. \emph{Mean}: mean-noise deployment, $\mu_\phi(s)$ for RTN, $\tanh(\mu)$ for DSRL and $z=0$ for $\pi_{0.5}$. \emph{$\alpha=0.1$}: learned standard deviations scaled by 0.1 and $\mathcal N(0,0.1^2I)$ for $\pi_{0.5}$, which is evaluated once per setting. \emph{$\alpha=1$}: sampling from each method's full learned distribution and from $\mathcal N(0,I)$ for $\pi_{0.5}$. In each column, the highest value is in bold and the second highest is underlined.}
    \setlength{\tabcolsep}{8pt}
    \begin{tabular}{@{}lrrrrrr@{}}
        \toprule
        & \multicolumn{3}{c}{Specialists} & \multicolumn{3}{c}{Generalist} \\
        \cmidrule(lr){2-4}\cmidrule(l){5-7}
        Method & Mean & $\alpha{=}0.1$ & $\alpha{=}1$ & Mean & $\alpha{=}0.1$ & $\alpha{=}1$ \\
        \midrule
        $\pi_{0.5}$ & 27.2 & 27.9 & 23.4 & 27.2 & 27.9 & 23.4 \\
        DSRL & $45.1\pm4.0$ & $45.3\pm3.8$ & $\mathbf{44.6}\pm3.6$ & $\underline{40.6}\pm11.6$ & $\underline{40.1}\pm11.9$ & $\mathbf{39.6}\pm10.5$ \\
        RTN & $\mathbf{50.2}\pm5.2$ & $\mathbf{50.0}\pm5.1$ & $\underline{38.8}\pm3.5$ & $\mathbf{46.5}\pm6.2$ & $\mathbf{46.3}\pm5.6$ & $\underline{33.2}\pm4.4$ \\
        \midrule
        RTN, no expert data & $\underline{45.9}\pm4.2$ & $\underline{45.9}\pm4.6$ & $33.4\pm2.2$ & $38.2\pm1.0$ & $37.8\pm1.1$ & $25.8\pm1.2$ \\
        \bottomrule
    \end{tabular}
    \label{tab:ten_task_details}
\end{table*}

\begin{table*}[t]
    \centering
    \small
    \caption{\textbf{Replaying versus refreshing noise on the ten tasks.} Average success (\%) over the ten tasks of RTN specialists and the ten-task generalist, each from one training run, with 200 evaluation episodes per task. \emph{Refreshing} redraws the candidates of the 200 oldest stored states at the start of every round. \emph{No refreshing} replays the candidates cached at collection time, as in all other experiments. Generator calls count all decoded candidates during training, relative to no refreshing.}
    \begin{tabular}{@{}lrrrrrrrr@{}}
        \toprule
        & \multicolumn{4}{c}{Specialists} & \multicolumn{4}{c}{Generalist} \\
        \cmidrule(lr){2-5}\cmidrule(l){6-9}
        Candidates & Mean & $\alpha=0.1$ & $\alpha=1$ & Gen.\ calls & Mean & $\alpha=0.1$ & $\alpha=1$ & Gen.\ calls \\
        \midrule
        No refreshing & 58.3 & 57.8 & 42.9 & $1\times$ & 53.7 & 52.8 & 38.3 & $1\times$ \\
        Refreshing & 26.3 & 26.7 & 24.4 & $9.1\times$ & 55.0 & 53.9 & 36.6 & $1.8\times$ \\
        \bottomrule
    \end{tabular}
    \label{tab:replay_vs_refresh}
\end{table*}

Table~\ref{tab:ten_task_details} reports the average success over the ten tasks, with the mean and standard deviation across training seeds. In the main deployment settings, the RTN specialists reach $50.0\pm5.1$\% at $\alpha=0.1$, compared with $44.6\pm3.6$\% for DSRL and 23.4\% for $\pi_{0.5}$ with their usual sampling procedures. The generalist shows the same ordering, with $46.3\pm5.6$\% for RTN and $39.6\pm10.5$\% for DSRL. Under sampling from the full learned distribution, RTN falls to $38.8\pm3.5$\% for the specialists and $33.2\pm4.4$\% for the generalist, below DSRL in both cases, whereas DSRL varies by about one point across the three deployment settings.

Unlike the 50-task generalist in Table~\ref{tab:expert_ablation}, the ten-task generalist depends on the expert transitions: without them it reaches $38.2\pm1.0$\% with mean noise (Table~\ref{tab:ten_task_details}), against $46.5\pm6.2$\% with them and 27.2\% for $\pi_{0.5}$, while the specialists lose less, $45.9\pm4.2$\% against $50.2\pm5.2$\%. 

\subsection{Learning Curves}
\label{sec:learning_curves}

\begin{figure*}[t]
    \centering
    \includegraphics[width=0.95\linewidth]{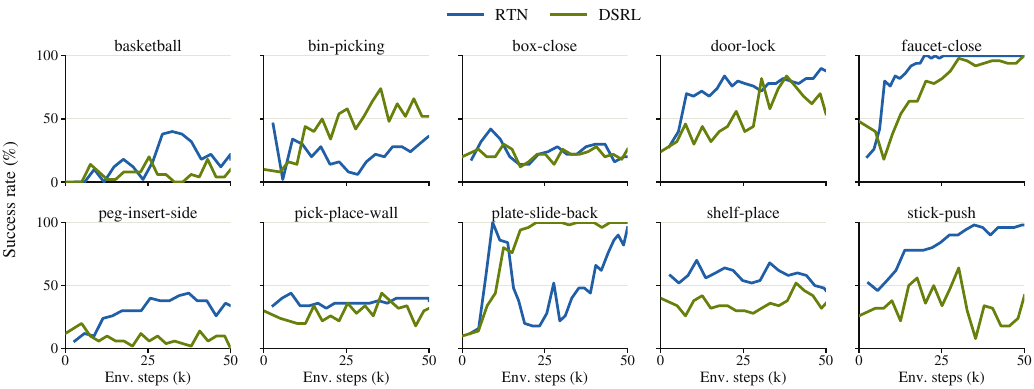}
    \caption{\textbf{Learning curves on the ten tasks.} Success rate (\%) of the RTN and DSRL specialists against environment steps for one training run, under each method's main-text deployment setting (RTN: $\alpha=0.1$; DSRL: its learned distribution). Each point is a 50-episode evaluation of a checkpoint saved during training.}
    \label{fig:learning_curves}
\end{figure*}

\begin{table*}[t]
    \centering
    \begin{minipage}[t]{0.48\linewidth}
        \centering
        \small
        \caption{\textbf{RTN versus test-time guidance.} Average success (\%) over the ten tasks for one training run, with 200 evaluation episodes per task. Best-of-$N$ samples $N$ noise vectors from $\mathcal N(0,I)$ and executes the generated chunk with the highest value under the critic of the corresponding RTN run; $N=1$ is the unguided $\pi_{0.5}$. $N$ is also the number of generator calls per chunk. The best value per column is in bold and the second best is underlined.}
        \setlength{\tabcolsep}{4pt}
        \begin{tabular}{@{}lrrr@{}}
            \toprule
            Method & $N$ & Specialists & Generalist \\
            \midrule
            $\pi_{0.5}$ & 1 & 23.4 & 23.4 \\
            $\pi_{0.5}$ + best-of-$N$ & 4 & 31.8 & 30.3 \\
            $\pi_{0.5}$ + best-of-$N$ & 16 & 37.4 & 35.8 \\
            $\pi_{0.5}$ + best-of-$N$ & 64 & 40.4 & 41.5 \\
            \midrule
            RTN, mean noise & 1 & \textbf{58.3} & \textbf{53.7} \\
            RTN, $\alpha=0.1$ & 1 & \underline{57.8} & \underline{52.8} \\
            \bottomrule
        \end{tabular}
        \label{tab:test_time_guidance}
    \end{minipage}\hfill
    \begin{minipage}[t]{0.48\linewidth}
        \centering
        \small
        \caption{\textbf{Tanh squashing of the noise.} Average success (\%) of the specialists over the ten tasks, averaged over three training seeds, with 200 evaluation episodes per task. Each method is trained with and without a tanh on its noise; the standard DSRL uses the tanh and the standard RTN does not.}
        \setlength{\tabcolsep}{4pt}
        \begin{tabular}{@{}llrrr@{}}
            \toprule
            Method & Tanh & Mean & $\alpha=0.1$ & $\alpha=1$ \\
            \midrule
            DSRL & yes & 47.4 & 47.1 & 46.3 \\
            DSRL & no & 2.4 & 2.4 & 2.4 \\
            \midrule
            RTN & yes & 50.3 & 50.7 & 40.9 \\
            RTN & no & 50.1 & 49.8 & 37.9 \\
            \bottomrule
        \end{tabular}
        \label{tab:tanh_squashing}
    \end{minipage}
\end{table*}

Figure~\ref{fig:learning_curves} shows how the success of the RTN and DSRL specialists develops during training on each of the ten tasks, for one training run, under each method's sampled deployment. On the tasks where RTN ends ahead, it typically improves earlier in training: on faucet-close, door-lock and stick-push, it reaches high success well before DSRL, and on stick-push DSRL never approaches RTN's level. DSRL learns more steadily on bin-picking and ends clearly higher there. Basketball, box-close and pick-place-wall show little progress for either method, and their curves stay close to each other. Plate-slide-back illustrates that RTN's training is not always monotonic: it solves the task early, drops sharply in the middle of training, and recovers by the end, whereas DSRL stays near perfect once it has learned.

\subsection{Replaying versus Refreshing Noise}
\label{sec:replay_vs_refresh}

RTN reuses the $K=64$ candidates cached at collection time for all later actor updates, reweighting them by importance ratios (Sec.~\ref{sec:replay_noise}). Refreshing instead draws new candidates from the current actor and decodes them with the generator, which reduces the importance-weight mismatch at the cost of additional generator calls. Table~\ref{tab:replay_vs_refresh} compares RTN without refreshing to refreshing that redraws the candidates of the 200 oldest stored states at the start of every round. The comparison is made for both the specialists and the generalist on the ten tasks, each from one training run.

Refreshing multiplies the generator calls during training by 9.1 for the specialists and by 1.8 for the generalist. For the specialists it lowers average success from 58.3\% to 26.3\% with mean noise and from 57.8\% to 26.7\% at $\alpha=0.1$. For the generalist, refreshing changes success by at most 1.7 points (55.0\% versus 53.7\% with mean noise, 53.9\% versus 52.8\% at $\alpha=0.1$, and 36.6\% versus 38.3\% with full sampling). Since refreshing adds generator calls without substantially improving success, and lowers it sharply for the specialists, all other experiments replay the candidates cached at collection time. We tested only one refresh schedule; which states to refresh, and how often, remains open for future work.

\begin{table*}[t]
    \centering
    \footnotesize
    \caption{\textbf{LIBERO-10 generalist, per task.} Success rates (\%) of $\pi_{0.5}$ and of DSRL and RTN generalists across the ten tasks, each from one training run after 500k environment steps, with 50 evaluation episodes per task. Both methods adapt without expert replay. \emph{Mean}: mean-noise deployment, $\mu_\phi(s)$ for RTN, $\tanh(\mu)$ for DSRL and $z=0$ for $\pi_{0.5}$. \emph{$\alpha=0.1$}: learned standard deviations scaled by 0.1 and $\mathcal N(0,0.1^2I)$ for $\pi_{0.5}$. \emph{$\alpha=1$}: sampling from each method's full learned distribution and from $\mathcal N(0,I)$ for $\pi_{0.5}$. The main text (Fig.~\ref{fig:generalist_libero}) reports full-distribution sampling for $\pi_{0.5}$ and DSRL and $\alpha=0.1$ for RTN (column names highlighted in bold). Task names abbreviate the LIBERO-10 instructions in benchmark order.}
    \begin{tabular}{@{}lrrrrrrrrr@{}}
        \toprule
        & \multicolumn{3}{c}{$\pi_{0.5}$} & \multicolumn{3}{c}{DSRL} & \multicolumn{3}{c}{RTN} \\
        \cmidrule(lr){2-4}\cmidrule(lr){5-7}\cmidrule(l){8-10}
        Task & \scriptsize Mean & \scriptsize $\alpha{=}0.1$ & \scriptsize $\boldsymbol{\alpha{=}1}$ & \scriptsize Mean & \scriptsize $\alpha{=}0.1$ & \scriptsize $\boldsymbol{\alpha{=}1}$ & \scriptsize Mean & \scriptsize $\boldsymbol{\alpha{=}0.1}$ & \scriptsize $\alpha{=}1$ \\
        \midrule
        1. soup and sauce in basket & 26.0 & 26.0 & 28.0 & 20.0 & 18.0 & 24.0 & 24.0 & 20.0 & 20.0 \\
        2. cheese and butter in basket & 80.0 & 76.0 & 68.0 & 86.0 & 86.0 & 88.0 & 80.0 & 82.0 & 78.0 \\
        3. stove on, moka pot on it & 60.0 & 56.0 & 60.0 & 66.0 & 60.0 & 64.0 & 74.0 & 76.0 & 66.0 \\
        4. bowl in drawer, close it & 94.0 & 94.0 & 94.0 & 90.0 & 86.0 & 90.0 & 86.0 & 82.0 & 74.0 \\
        5. two mugs on two plates & 46.0 & 52.0 & 68.0 & 72.0 & 70.0 & 74.0 & 64.0 & 60.0 & 62.0 \\
        6. book in caddy & 0.0 & 0.0 & 0.0 & 0.0 & 0.0 & 0.0 & 0.0 & 0.0 & 0.0 \\
        7. mug on plate, pudding right & 62.0 & 62.0 & 56.0 & 58.0 & 50.0 & 46.0 & 52.0 & 56.0 & 50.0 \\
        8. soup and cheese in basket & 44.0 & 40.0 & 34.0 & 28.0 & 30.0 & 38.0 & 46.0 & 52.0 & 32.0 \\
        9. both moka pots on stove & 22.0 & 22.0 & 4.0 & 6.0 & 4.0 & 2.0 & 24.0 & 18.0 & 18.0 \\
        10. mug in microwave, close it & 20.0 & 14.0 & 14.0 & 24.0 & 24.0 & 26.0 & 20.0 & 22.0 & 22.0 \\
        \midrule
        All 10 tasks & 45.4 & 44.2 & 42.6 & 45.0 & 42.8 & 45.2 & 47.0 & 46.8 & 42.2 \\
        \bottomrule
    \end{tabular}
    \label{tab:generalist_libero_tasks}
\end{table*}

\subsection{RTN versus Test-Time Guidance}
\label{sec:test_time_guidance}

The critic $Q_\psi$ learned during training can also steer the generator without a noise actor. Best-of-$N$ guidance draws $N$ noise samples from the prior $\mathcal N(0,I)$ at each decision, decodes each with $G$, and executes the chunk with the highest critic value. Table~\ref{tab:test_time_guidance} compares this selection with RTN on the ten-task specialists and the ten-task generalist, using the critic trained in each RTN run. Best-of-$N$ needs $N$ generator calls per chunk at deployment, whereas RTN draws one noise sample and makes one call.

For the specialists, best-of-$N$ improves on $\pi_{0.5}$ as $N$ grows but stays well below RTN: it reaches 31.8\%, 37.4\% and 40.4\% for $N=4$, 16 and 64, against 23.4\% for $\pi_{0.5}$ and 57.8\% for RTN with $\alpha=0.1$. For the generalist, it reaches 30.3\%, 35.8\% and 41.5\%, against 52.8\% for RTN with $\alpha=0.1$. Best-of-$N$ also needs $N$ generator calls per chunk, so its deployment cost grows with $N$. RTN amortizes this search into the noise actor during training and needs one noise sample and one generator call per chunk.

\subsection{Tanh Squashing of the Noise}
\label{sec:tanh_squashing}

DSRL passes its Gaussian sample through a tanh before the generator, whereas RTN feeds the Gaussian sample to the generator directly. The tanh maps each of the 32 noise coordinates into $(-1,1)$, so DSRL's noise always stays inside a bounded region around the origin. Table~\ref{tab:tanh_squashing} compares both methods with and without sample-level tanh squashing. RTN trained with tanh reaches 50.3\% with mean noise, 50.7\% at $\alpha=0.1$ and 40.9\% with sampling from the full learned distribution, compared with 50.1\%, 49.8\% and 37.9\% without tanh: the tanh leaves RTN's mean-noise and $\alpha=0.1$ success essentially unchanged and narrows its drop under full sampling.

DSRL trained without tanh fails to learn. It reaches 2.4\% in every deployment setting: 0\% on nine of the ten tasks and 24--25\% on door-lock, close to $\pi_{0.5}$ there. In this ablation, removing sample-level tanh squashing from DSRL caused the learned
standard deviations to reach their imposed upper bound and the means to grow to
large magnitudes. The resulting noise lay in regions with negligible probability under
the standard-normal prior. The entropy term encourages larger variances but does
not directly penalize mean drift. RTN uses an explicit KL penalty toward the prior.

\begin{table}[t]
    \centering
    \small
    \caption{\textbf{Noise aliasing for DSRL.} Average success (\%) of the specialists over the ten tasks, with 200 evaluation episodes per task, after 50k environment steps. DSRL-NA is one training run per task; DSRL-SAC and RTN are averaged over five training seeds (Table~\ref{tab:ten_task_details}).}
    \setlength{\tabcolsep}{4pt}
    \begin{tabular}{@{}lrrr@{}}
        \toprule
        Method & Mean & $\alpha=0.1$ & $\alpha=1$ \\
        \midrule
        $\pi_{0.5}$ & 27.2 & 27.9 & 23.4 \\
        DSRL-SAC & 45.1 & 45.3 & 44.6 \\
        DSRL-NA & 41.0 & 40.5 & 39.7 \\
        RTN & 50.2 & 50.0 & 38.8 \\
        \bottomrule
    \end{tabular}
    \label{tab:dsrl_na}
\end{table}

\subsection{Noise Aliasing for DSRL}
\label{sec:dsrl_na}

DSRL-NA learns an action-space critic, like RTN, and then fits a noise-space critic to its predictions on generated noise--action pairs, so it can also use transitions without recorded noise (Sec.~\ref{sec:related_work}). We train it on each of the ten tasks for 50k environment steps with the same update schedule as RTN: two critic updates per collected chunk and eight actor updates per episode. Its entropy temperature is updated after every critic update. It uses the same expert demonstrations as RTN and the network sizes and learning rates of our DSRL baseline. Because DSRL-NA decodes new actions within every critic update, the generator budget limits its critic batch to 32, and the noise-space critic is distilled after every critic update on 256 noise--action pairs.

Table~\ref{tab:dsrl_na} reports the ten-task averages. DSRL-NA does improve on $\pi_{0.5}$, but stays below DSRL-SAC in every deployment setting and below RTN except under full-distribution sampling ($\alpha=1$). DSRL-NA is also far more expensive to train. As it decodes fresh actions inside every critic update, a 50k-step run on one task takes about 10 hours, against about 1.4 hours for RTN and 0.8 hours for DSRL-SAC. We therefore use DSRL-SAC as our DSRL baseline throughout.

\begin{table*}[p]
    \centering
    \footnotesize
    \setlength{\tabcolsep}{3.0pt}
    \renewcommand{\arraystretch}{0.95}%
    \caption{\textbf{All 50 MetaWorld results per task: specialists and generalist.} Success rates (\%) with 200 evaluation episodes per task, for $\pi_{0.5}$, the task-specific noise actors (\emph{specialists}, 50k environment steps each) and one noise actor shared across all 50 tasks (\emph{generalist}, 500k steps). DSRL and RTN values are means over five training seeds for the specialists and three for the generalist. \emph{Mean}: mean-noise deployment, $\mu_\phi(s)$ for RTN, $\tanh(\mu)$ for DSRL and $z=0$ for $\pi_{0.5}$. \emph{$\alpha=0.1$}: learned standard deviations scaled by 0.1 and $\mathcal N(0,0.1^2I)$ for $\pi_{0.5}$. \emph{$\alpha=1$}: sampling from each method's full learned distribution and from $\mathcal N(0,I)$ for $\pi_{0.5}$. The main text reports full-distribution sampling for $\pi_{0.5}$ and DSRL and $\alpha=0.1$ for RTN (column names highlighted in bold).}
    \begin{tabular}{@{}l@{\hspace{6pt}}rrr@{\hspace{8pt}}rrr@{\hspace{5pt}}rrr@{\hspace{8pt}}rrr@{\hspace{5pt}}rrr@{}}
        \toprule
        & \multicolumn{3}{c}{} & \multicolumn{6}{c}{Specialists} & \multicolumn{6}{c}{Generalist} \\
        \cmidrule(lr){5-10}\cmidrule(l){11-16}
        & \multicolumn{3}{c}{$\pi_{0.5}$} & \multicolumn{3}{c}{DSRL} & \multicolumn{3}{c}{RTN} & \multicolumn{3}{c}{DSRL} & \multicolumn{3}{c}{RTN} \\
        \cmidrule(lr){2-4}\cmidrule(lr){5-7}\cmidrule(lr){8-10}\cmidrule(lr){11-13}\cmidrule(l){14-16}
        Task & \scriptsize Mean & \scriptsize $\alpha{=}0.1$ & \scriptsize $\boldsymbol{\alpha{=}1}$ & \scriptsize Mean & \scriptsize $\alpha{=}0.1$ & \scriptsize $\boldsymbol{\alpha{=}1}$ & \scriptsize Mean & \scriptsize $\boldsymbol{\alpha{=}0.1}$ & \scriptsize $\alpha{=}1$ & \scriptsize Mean & \scriptsize $\alpha{=}0.1$ & \scriptsize $\boldsymbol{\alpha{=}1}$ & \scriptsize Mean & \scriptsize $\boldsymbol{\alpha{=}0.1}$ & \scriptsize $\alpha{=}1$ \\
        \midrule
        \multicolumn{16}{l}{\textit{Easy (28 tasks)}} \\
        button-press & 100.0 & 100.0 & 100.0 & 95.5 & 95.2 & 95.4 & 99.4 & 99.4 & 89.5 & 99.8 & 99.5 & 99.0 & 99.0 & 98.7 & 85.0 \\
        button-press-topdown & 100.0 & 100.0 & 100.0 & 96.0 & 95.8 & 97.0 & 100.0 & 100.0 & 95.8 & 96.7 & 97.0 & 99.5 & 100.0 & 100.0 & 98.0 \\
        button-press-topdown-wall & 100.0 & 100.0 & 97.5 & 91.7 & 91.9 & 92.6 & 100.0 & 100.0 & 93.8 & 99.0 & 99.0 & 99.8 & 100.0 & 100.0 & 91.3 \\
        button-press-wall & 99.0 & 99.0 & 98.5 & 99.4 & 99.6 & 99.8 & 100.0 & 100.0 & 91.4 & 96.5 & 96.0 & 96.7 & 97.0 & 96.5 & 83.7 \\
        coffee-button & 98.5 & 98.5 & 97.5 & 98.5 & 98.9 & 98.9 & 98.0 & 98.0 & 90.6 & 96.7 & 96.7 & 96.7 & 96.5 & 96.7 & 91.7 \\
        dial-turn & 18.0 & 17.5 & 7.5 & 43.3 & 42.4 & 41.4 & 65.6 & 65.7 & 43.5 & 28.7 & 28.2 & 27.5 & 22.8 & 22.3 & 7.3 \\
        door-close & 100.0 & 100.0 & 100.0 & 100.0 & 100.0 & 100.0 & 100.0 & 100.0 & 100.0 & 100.0 & 100.0 & 100.0 & 100.0 & 100.0 & 100.0 \\
        door-lock & 25.0 & 25.0 & 21.0 & 60.0 & 60.5 & 63.3 & 77.4 & 77.0 & 50.9 & 44.7 & 44.7 & 45.2 & 48.0 & 46.0 & 33.5 \\
        door-open & 95.0 & 94.5 & 92.0 & 98.9 & 98.5 & 98.7 & 97.2 & 97.1 & 81.0 & 95.0 & 94.8 & 94.3 & 91.8 & 93.3 & 68.3 \\
        door-unlock & 67.5 & 69.0 & 46.0 & 82.7 & 82.2 & 81.2 & 69.0 & 68.7 & 50.8 & 71.2 & 70.3 & 71.0 & 67.0 & 67.3 & 41.7 \\
        drawer-close & 100.0 & 100.0 & 99.5 & 99.1 & 98.9 & 99.2 & 92.1 & 93.2 & 95.3 & 100.0 & 99.8 & 99.8 & 98.3 & 97.8 & 91.8 \\
        drawer-open & 97.5 & 98.5 & 98.0 & 100.0 & 100.0 & 100.0 & 100.0 & 99.9 & 96.8 & 91.5 & 91.3 & 93.3 & 96.5 & 95.5 & 72.2 \\
        faucet-close & 16.5 & 19.0 & 24.0 & 98.5 & 98.5 & 97.3 & 98.9 & 99.5 & 85.1 & 63.0 & 61.3 & 60.0 & 34.8 & 36.7 & 53.2 \\
        faucet-open & 98.5 & 98.5 & 99.0 & 100.0 & 100.0 & 100.0 & 100.0 & 100.0 & 94.4 & 94.7 & 94.8 & 95.2 & 98.7 & 98.3 & 89.3 \\
        handle-press & 100.0 & 100.0 & 100.0 & 99.7 & 99.6 & 99.4 & 93.4 & 93.4 & 94.5 & 93.5 & 94.2 & 96.2 & 91.2 & 91.2 & 92.0 \\
        handle-press-side & 100.0 & 100.0 & 100.0 & 99.8 & 99.9 & 99.9 & 99.2 & 99.3 & 95.0 & 99.8 & 99.8 & 100.0 & 98.0 & 97.7 & 85.3 \\
        handle-pull & 0.0 & 0.0 & 0.0 & 21.4 & 21.1 & 22.1 & 25.2 & 25.3 & 8.8 & 26.3 & 26.8 & 24.8 & 0.0 & 0.5 & 0.2 \\
        handle-pull-side & 1.5 & 1.5 & 5.0 & 21.0 & 21.8 & 21.3 & 12.4 & 12.7 & 2.6 & 17.5 & 19.2 & 18.3 & 3.5 & 3.8 & 0.8 \\
        lever-pull & 54.0 & 55.0 & 51.0 & 50.7 & 51.3 & 50.4 & 46.8 & 46.4 & 37.7 & 35.5 & 36.0 & 34.2 & 42.5 & 43.3 & 30.2 \\
        peg-unplug-side & 33.0 & 28.0 & 37.5 & 41.3 & 42.2 & 43.3 & 37.0 & 36.6 & 28.4 & 29.8 & 31.7 & 34.5 & 15.5 & 14.0 & 22.3 \\
        plate-slide & 69.5 & 68.5 & 53.5 & 71.2 & 71.0 & 70.5 & 62.5 & 62.2 & 60.1 & 51.2 & 52.2 & 52.3 & 61.2 & 61.7 & 42.7 \\
        plate-slide-back & 19.0 & 19.5 & 20.5 & 76.4 & 76.1 & 76.7 & 67.5 & 69.3 & 78.9 & 90.0 & 91.7 & 84.7 & 61.0 & 60.5 & 68.8 \\
        plate-slide-back-side & 100.0 & 100.0 & 99.0 & 71.9 & 70.9 & 77.8 & 100.0 & 100.0 & 91.0 & 99.7 & 99.8 & 98.7 & 100.0 & 100.0 & 92.0 \\
        plate-slide-side & 100.0 & 99.5 & 94.5 & 99.9 & 99.7 & 99.2 & 99.8 & 100.0 & 98.1 & 97.7 & 97.7 & 97.3 & 100.0 & 100.0 & 95.7 \\
        reach & 29.5 & 29.5 & 21.0 & 26.0 & 26.0 & 25.1 & 42.1 & 42.1 & 37.9 & 25.2 & 25.5 & 25.3 & 31.0 & 30.7 & 23.2 \\
        reach-wall & 97.5 & 97.5 & 83.0 & 96.8 & 97.1 & 96.9 & 80.6 & 80.7 & 73.0 & 84.8 & 84.0 & 86.2 & 96.3 & 96.5 & 64.3 \\
        window-close & 100.0 & 100.0 & 100.0 & 100.0 & 100.0 & 100.0 & 100.0 & 100.0 & 96.9 & 100.0 & 100.0 & 100.0 & 100.0 & 100.0 & 95.7 \\
        window-open & 100.0 & 100.0 & 100.0 & 99.0 & 99.0 & 99.3 & 99.8 & 99.8 & 91.9 & 100.0 & 100.0 & 100.0 & 100.0 & 100.0 & 98.5 \\
        \midrule
        \multicolumn{16}{l}{\textit{Medium (11 tasks)}} \\
        basketball & 1.0 & 0.0 & 1.5 & 6.5 & 5.9 & 5.4 & 4.3 & 3.9 & 5.8 & 8.5 & 8.5 & 8.7 & 1.0 & 0.8 & 4.3 \\
        bin-picking & 44.5 & 42.5 & 30.5 & 59.7 & 60.1 & 57.9 & 34.0 & 33.5 & 30.9 & 17.8 & 16.0 & 18.2 & 30.3 & 30.5 & 19.7 \\
        box-close & 22.5 & 21.0 & 28.0 & 29.2 & 30.4 & 27.3 & 16.5 & 17.2 & 11.0 & 32.2 & 33.8 & 31.5 & 27.5 & 26.7 & 7.7 \\
        coffee-pull & 72.5 & 70.0 & 73.0 & 82.1 & 83.0 & 82.7 & 77.3 & 78.5 & 63.9 & 76.2 & 76.7 & 75.3 & 77.5 & 74.8 & 63.8 \\
        coffee-push & 72.0 & 71.0 & 65.5 & 81.5 & 81.4 & 80.9 & 74.4 & 74.0 & 64.3 & 65.7 & 68.2 & 67.0 & 65.3 & 65.0 & 60.8 \\
        hammer & 10.0 & 10.5 & 5.5 & 15.1 & 17.2 & 16.9 & 13.8 & 15.1 & 6.1 & 14.3 & 14.5 & 11.3 & 12.8 & 12.7 & 3.8 \\
        peg-insert-side & 6.0 & 7.0 & 15.0 & 4.5 & 4.3 & 6.9 & 21.6 & 21.1 & 10.8 & 8.5 & 9.2 & 10.3 & 14.0 & 11.7 & 6.3 \\
        push-wall & 81.5 & 79.5 & 82.0 & 84.1 & 85.2 & 85.6 & 83.3 & 82.8 & 73.3 & 86.7 & 87.3 & 87.7 & 88.8 & 89.2 & 64.7 \\
        soccer & 5.5 & 4.5 & 8.0 & 14.4 & 14.3 & 16.0 & 3.5 & 4.0 & 6.1 & 3.5 & 4.2 & 4.7 & 0.0 & 0.3 & 1.2 \\
        sweep & 88.0 & 91.0 & 57.5 & 76.6 & 75.9 & 73.2 & 88.4 & 88.4 & 45.9 & 49.3 & 48.8 & 47.2 & 73.7 & 75.8 & 18.5 \\
        sweep-into & 64.0 & 63.5 & 57.5 & 67.2 & 67.4 & 69.6 & 85.9 & 86.7 & 77.0 & 71.2 & 70.5 & 68.2 & 69.8 & 70.2 & 64.7 \\
        \midrule
        \multicolumn{16}{l}{\textit{Hard (6 tasks)}} \\
        assembly & 41.0 & 41.0 & 16.5 & 82.6 & 82.2 & 79.3 & 55.6 & 57.6 & 45.0 & 76.3 & 77.3 & 72.3 & 67.3 & 67.3 & 31.5 \\
        hand-insert & 23.5 & 22.5 & 19.0 & 22.2 & 22.7 & 21.3 & 34.8 & 34.6 & 36.7 & 20.8 & 20.7 & 22.0 & 25.7 & 25.2 & 26.0 \\
        pick-out-of-hole & 0.0 & 0.0 & 0.0 & 0.0 & 0.0 & 0.0 & 0.0 & 0.0 & 2.7 & 0.0 & 0.0 & 0.0 & 0.0 & 0.0 & 0.3 \\
        pick-place & 38.0 & 38.5 & 43.5 & 43.3 & 44.1 & 43.0 & 44.0 & 44.4 & 40.5 & 35.8 & 35.8 & 35.0 & 34.0 & 34.0 & 31.8 \\
        push & 75.5 & 75.0 & 81.5 & 83.4 & 83.9 & 84.0 & 81.2 & 81.2 & 69.4 & 75.8 & 75.7 & 76.7 & 77.3 & 76.2 & 60.5 \\
        push-back & 21.0 & 20.0 & 29.5 & 42.4 & 42.6 & 40.5 & 70.1 & 70.0 & 51.7 & 31.3 & 31.3 & 27.0 & 16.2 & 16.3 & 13.3 \\
        \midrule
        \multicolumn{16}{l}{\textit{Very hard (5 tasks)}} \\
        disassemble & 64.5 & 66.5 & 62.5 & 74.2 & 75.4 & 76.7 & 74.3 & 73.2 & 54.9 & 57.8 & 60.0 & 56.7 & 57.5 & 57.7 & 41.2 \\
        pick-place-wall & 32.0 & 36.0 & 38.5 & 39.8 & 41.3 & 37.5 & 37.9 & 36.6 & 29.4 & 36.7 & 36.7 & 36.0 & 36.5 & 38.3 & 18.3 \\
        shelf-place & 45.5 & 48.5 & 34.5 & 44.2 & 43.1 & 41.7 & 51.6 & 50.7 & 25.8 & 43.2 & 43.5 & 43.0 & 40.5 & 41.0 & 19.2 \\
        stick-pull & 57.0 & 58.0 & 51.0 & 60.1 & 58.9 & 59.3 & 70.1 & 69.9 & 29.4 & 55.3 & 57.7 & 56.3 & 59.2 & 58.8 & 28.0 \\
        stick-push & 59.5 & 60.0 & 20.0 & 32.2 & 32.3 & 31.9 & 91.9 & 91.4 & 59.1 & 55.5 & 54.5 & 51.0 & 79.8 & 79.8 & 36.7 \\
        \midrule
        All 50 tasks & 58.9 & 58.9 & 55.3 & 65.7 & 65.8 & 65.7 & 67.6 & 67.6 & 57.9 & 61.0 & 61.3 & 60.7 & 60.1 & 60.0 & 48.8 \\
        \bottomrule
    \end{tabular}
    \label{tab:metaworld_tasks}
    \label{tab:all_task_details}
    \label{tab:generalist_metaworld_tasks}
\end{table*}

\end{document}